\documentclass[10pt,twocolumn,letterpaper]{article}
\usepackage[T1]{fontenc}
\usepackage[pagenumbers]{cvpr}

\usepackage{microtype}

\usepackage{booktabs}
\usepackage{array}
\usepackage{colortbl}
\usepackage[skins]{tcolorbox}
\usepackage{placeins}
\usepackage{fontawesome5}
\definecolor{supppurple}{HTML}{7662AA}
\definecolor{suppblue}{HTML}{3978BF}
\newtcolorbox{modeloutputbox}[1]{colback=suppblue!4,colframe=suppblue!60!black,colbacktitle=suppblue!12,coltitle=black,fonttitle=\bfseries\footnotesize,title={#1},fontupper=\small,boxrule=.5pt,arc=1.5mm,left=5pt,right=5pt,top=5pt,bottom=5pt,before skip=7pt,after skip=7pt}
\newtcolorbox{observedcasebox}[1]{colback=supppurple!4,colframe=supppurple!70!black,colbacktitle=supppurple!14,coltitle=black,fonttitle=\bfseries\footnotesize,title={#1},fontupper=\small,boxrule=.5pt,arc=1.5mm,left=5pt,right=5pt,top=5pt,bottom=5pt,before skip=7pt,after skip=7pt}
\definecolor{snookergreen}{RGB}{22,104,89}
\definecolor{evidenceblue}{RGB}{45,86,145}
\definecolor{draftorange}{RGB}{164,84,27}
\newtcolorbox{snookerbox}[1][]{
  enhanced,
  colback=black!3,
  colframe=snookergreen,
  boxrule=0.75pt,
  arc=2.2mm,
  left=2.5mm,right=2.5mm,top=1.6mm,bottom=1.6mm,
  drop shadow={opacity=0.22},
  fontupper=\small,
  before skip=5pt,after skip=5pt,
  #1
}
\usepackage[pagebackref,breaklinks,colorlinks,allcolors=evidenceblue]{hyperref}
\newlength{\snookerTitleCapHeight}
\newcommand{\snookerTitleWordmark}{%
  \settoheight{\snookerTitleCapHeight}{B}%
  \raisebox{-0.086\snookerTitleCapHeight}{%
    \includegraphics[height=1.45\snookerTitleCapHeight]{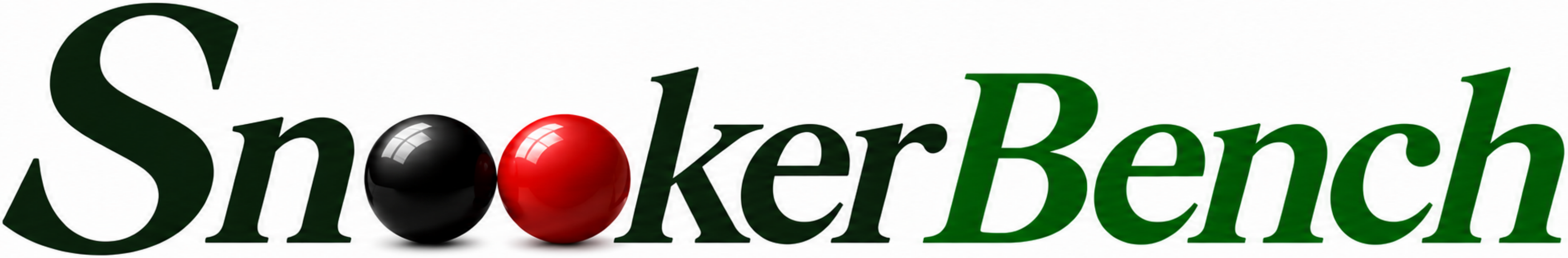}}%
}
\hypersetup{pdftitle={SnookerBench: From Visual Perception to Physical Prediction}}
\title{\texorpdfstring{\snookerTitleWordmark}{SnookerBench}: From Visual Perception to Physical Prediction}
\author{%
Zongze Du$^{1}$\quad Tianhua Gong$^{2}$\quad Jiuhe Shu$^{1}$\quad Hao Zhong$^{1}$\quad Haokai Zhang$^{1}$\\
Yu Bo$^{1}$\quad Mingyu Liu$^{1}$\quad Ke Liu$^{1}$\quad Hao Chen$^{1}$\quad Chunhua Shen$^{1}$\\[4pt]
{\normalsize $^{1}$Zhejiang University\qquad $^{2}$The University of Hong Kong}\\[6pt]
{\small\faGlobe~\href{https://snookerai.github.io/snookerbench/}{\texttt{snookerai.github.io/snookerbench}}}\\[2pt]
{\small\faGithub~Code: \href{https://github.com/snookerai/snookerbench}{Benchmark}\,$\cdot$\,\href{https://github.com/snookerai/snooker-vlm}{Training}\qquad
\faDatabase~\href{https://modelscope.cn/datasets/snookerai/SnookerBench}{Dataset}\qquad
\faCube~Models: \href{https://modelscope.cn/models/snookerai/SnookerBench-PointSFT-27B}{Point SFT}\,$\cdot$\,\href{https://modelscope.cn/models/snookerai/SnookerBench-DirectRL-27B}{Direct RL}}}

\begin{document}
\twocolumn[{%
\renewcommand\twocolumn[1][]{#1}%
\maketitle
\vspace{-24pt}
\begingroup
\centering
\includegraphics[width=\textwidth]{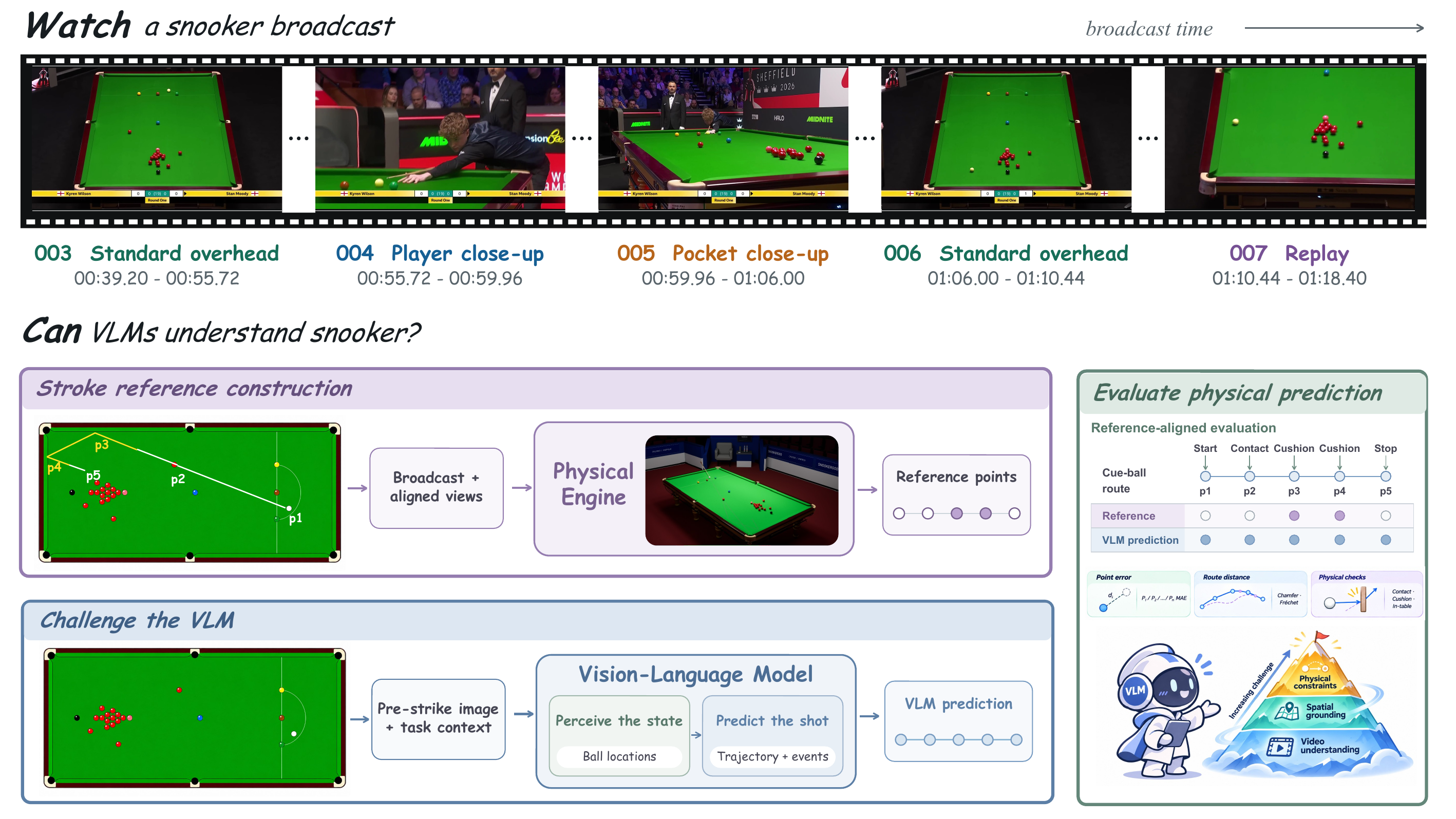}\par
\captionsetup{type=figure,skip=4pt,belowskip=0pt}
\caption{\textbf{Overview of SnookerBench.} Top: segments 003--007 show broadcast view changes and replay around a stroke. Center: the reference-construction branch organizes aligned broadcast evidence into reference routes, while the model branch receives only a pre-strike image and task context to predict the cue-ball route and events. Right: evaluation separates visible-start grounding and planning-reference agreement at selected contact/stop positions from predicted routes and physics-related geometric checks. Reference construction and model evaluation are separate stages; our physical-validation engine checks constraints on model outputs. Example routes illustrate the representation, and reference agreement and geometric checks do not certify full physical feasibility.}
\label{fig:overview}
\par
\endgroup

\vspace{6pt}
}]
\begin{abstract}
Broadcast sports footage links visual observations to action outcomes, but camera cuts and occlusions complicate stroke-level supervision. We present SnookerBench, which converts snooker broadcasts into pre-strike observations and event-annotated reference routes through camera recognition, stroke alignment, and trajectory reconstruction. The stroke data contain 6,398 training examples and 256 evaluation examples, accompanied by a single-match camera-classification study. The benchmark distinguishes planning target and position choices from predicting motion paths and physical consistency, while diagnosing models through joint route responses. Evaluation of current models shows that precise start localization coexists with substantial stopping-position error, with a best model stopping MAE of 118.19 pixels. Thinking-enabled chain-of-thought SFT of a 27B model improves first-contact reference agreement but leaves substantial stopping error, motivating separate assessment of target-contact planning and whole-route physical prediction.
\end{abstract}
\section{Introduction}
\label{sec:intro}

Snooker combines strategic decision-making with continuous physical dynamics, offering both a valuable research setting for visual intelligence and commercial opportunities in broadcasting, coaching, and player training. Players strike a white cue ball to pot legal object balls for points or play safety to restrict an opponent's opportunities~\cite{wpbsa2024rules}. A shot must account for both the immediate target and how the cue ball's final position affects subsequent attacking and defensive options; executing that choice depends on continuous motion shaped by velocity, spin, and collision mechanics~\cite{mathavan2010cushion}. This coupling makes snooker a useful setting for studying how visual observations relate to action outcomes. In practice, snooker forms part of a global cue-sports industry: Mordor Intelligence estimates the broader billiards and snooker equipment market at USD 350.86 million in 2025~\cite{mordor2026billiards}. Reliable match understanding could therefore support trajectory visualization in broadcasts, tactical review for coaches, and training feedback for recreational players.

Understanding snooker shots from real video, however, requires inferring player intent and predicting motion from incomplete physical information. First, the same table layout can support potting, positional play, or safety, so static ball coordinates do not uniquely specify which ball a player intends to strike or where the cue ball should finish. Second, pre-strike images do not fully reveal stroke velocity, spin, or friction, so even accurate ball localization cannot uniquely determine the subsequent trajectory~\cite{mathavan2010cushion}. Prior billiards AI has made progress in simulated eight-ball search~\cite{smith2007pickpocket}, break-shot analytics~\cite{zhang2024billiards}, and physics-engine-grounded language assistance or synthetic collision benchmarks~\cite{memery2025cuetip,wang2026billiardphys}, but these settings do not by themselves address recovering shot evidence from edited match footage. A benchmark grounded in real broadcasts must therefore distinguish what the scene reveals, what a player may intend, and what the physical interaction may produce.

We introduce \textbf{SnookerBench}, which converts real match broadcasts into traceable stroke-level data for evaluating shot planning and physical prediction. Constructing these data requires handling camera cuts and replays that distribute preparation, contact, and final stopping positions across views. Inspired by SoccerNet-v2's association of events and camera shots~\cite{deliege2021soccernetv2} and MatchTime's emphasis on temporal alignment~\cite{rao2024matchtime}, our pipeline identifies informative views, aligns strokes using scoreboard and motion cues, and reconstructs event-annotated cue-ball routes. Direct observations, reconstructed portions, and unresolved gaps remain explicitly distinguished; subsequent footage constructs references rather than serving as model input. The benchmark then measures contact and stopping agreement with recorded play, together with route distances and physical-validation checks, separating visual grounding, planning reference agreement, and physical prediction.

Our evaluation reveals a gap between precise visual localization and reliable physical prediction, with improvements in first-contact agreement not guaranteeing better whole-route forecasts. Leading models localize the visible cue ball at 0.75 pixels MAE, yet the best model stopping MAE remains 118.2 pixels versus 89.1 for the human expert aggregate; model Prediction Pass reaches at most 48.4\% on contact-eligible strokes. Thinking-enabled CoT SFT of a 27B model reduces first-contact MAE from 44.5 to 37.7 pixels and raises Prediction Pass from 21.9\% to 23.7\%, while stopping MAE increases from 159.3 to 162.1 pixels. These configuration-level results support separate assessment of first-contact agreement and whole-route physical prediction, without isolating causal effects of reasoning mode or pretraining data.

In summary, our main contributions are threefold:
\begingroup
\renewcommand{\labelitemi}{$\bullet$}
\begin{itemize}
    \item A traceable data pipeline converting snooker broadcasts into 6,398 training and 256 evaluation strokes (100\% simulator-replayable) with expert-guided CoT rationales for a training subset.
    \item A suite of linked benchmark tasks and a physical-validation engine that disentangle visual grounding, shot planning, and continuous physical prediction.
    \item Evaluations of current models and domain-fine-tuned configurations, with reference-complexity analyses identifying gaps between first-contact agreement and whole-route physical prediction.
\end{itemize}
\endgroup

\section{Background}
\label{sec:background}
\subsection{Related Work}
\noindent\textbf{Development and Evaluation of Multimodal Models.} Capabilities of multimodal large language models (MLLMs) are rapidly expanding from foundational visual perception to long-video comprehension---with Gemini 4 Argon reaching 91.7\% on LVBench~\cite{wang2025lvbench,google2026argon}---and sustained multi-step planning in digital environments, exemplified by coding and computer-use agents such as GPT-6 Astra~\cite{openai2026astra}. In parallel, evaluation benchmarks have evolved toward fine-grained capability diagnosis. Video-MME evaluates temporal comprehension across video durations~\cite{fu2025videomme}, Grounding-Bench links visual-chat responses to explicit image regions~\cite{zhang2024llavagrounding}, and BLINK probes fine-grained visual perception~\cite{fu2024blink}. SpatialVLM studies spatial reasoning~\cite{chen2024spatialvlm}, while EmbSpatial-Bench and VSI-Bench assess spatial relations, distances, directions, and route planning in embodied and video scenes~\cite{du2024embspatial,yang2025thinking}. Synthetic benchmarks such as PHYRE, CLEVRER, and Physion probe physical reasoning through interaction, causal events, and outcome prediction~\cite{bakhtin2019phyre,yi2020clevrer,bear2021physion}. Moving closer to interaction, PhysBench probes object properties, relationships, and physical dynamics~\cite{chow2025physbench}, while EgoPlan-Bench evaluates goal-directed action selection from task progress and egocentric observations~\cite{chen2026egoplan}. Together, these benchmarks trace a progression from perceiving scenes to representing space and selecting high-level actions.

\noindent\textbf{An Intermediate Bridge Toward Physical AI.} As multimodal intelligence extends beyond digital interfaces toward Physical AI, frontier models are increasingly tested on embodied control: vision-language-action models transfer web knowledge to robotic manipulation~\cite{zitkovich2023rt2}, Anthropic reports a 64.9\% success rate for Claude Fable 5.2 on RoboDojo Sim~\cite{anthropic2026fable52}, and general-purpose MLLMs are directly deployed on physical robotic arms~\cite{leet2026bitter}. Yet direct hardware deployment reveals persistent bottlenecks in precision and action efficiency~\cite{leet2026bitter}, where end-to-end execution failures conflate errors in visual perception, strategic intent, physical dynamics prediction, and low-level motor control. This gap underscores the importance of an \textit{intermediate evaluation link} on the path to Physical AI---testing whether models can connect observed visual scenes and intended actions to reliable, continuous physical predictions as an offline prerequisite to embodied actuation. Unlike sports-video benchmarks centered on fine-grained action recognition, event spotting, and commentary alignment~\cite{shao2020finegym,li2021multisports,deliege2021soccernetv2,rao2024matchtime}, structured multi-agent tactical models~\cite{wang2024tacticai}, or break-shot analytics and simulator-grounded pool systems~\cite{zhang2024billiards,memery2025cuetip,wang2026billiardphys}, SnookerBench operationalizes this intermediate testbed directly on real match video. Its fixed table geometry, finite objects, and explicit rules cleanly constrain the state space without hardware actuation noise, while partially observed strokes and spin-dependent trajectories preserve the core difficulties of bridging visual grounding, goal-directed planning, and physical prediction.

\subsection{Snooker Strategy and Physics}
\label{sec:snooker-background}
Snooker combines scoring with precise control of future ball positions. Within an individual game (\emph{frame}), a player's uninterrupted turn is a \emph{visit}; the cue ball is struck to pot legal object balls, alternating reds and colors before ordered color clearance~\cite{wpbsa2024rules}. Attacking play balances potting with cue-ball positioning for the subsequent stroke, whereas safety play seeks to restrict the opponent's options. This creates a chess-like strategic structure, yet execution difficulty is physically bounded by distance, cut angle, and available route corridors~\cite{alciatore2018margin}. Good positional play therefore cannot be judged solely by Euclidean proximity to the next ball.

Meanwhile, stroke physics extends well beyond idealized elastic collisions: cue-induced spin (top, screw, stun, and side) and cloth friction govern post-contact cue-ball deflection and cushion rebounds~\cite{domenech2008collisions,mathavan2010cushion}. Tangential ball--ball friction at impact also induces \emph{throw}, deflecting the object ball away from the line joining the ball centers~\cite{alciatore2025throw}. Because a pre-strike frame does not explicitly reveal stroke speed or spin, the same visible layout physically admits multiple post-contact trajectories. These domain properties motivate our two-stage design: first reconstructing traceable stroke-level routes from multi-view match broadcasts (Sec.~\ref{sec:sources}), and then disentangling visual grounding, shot planning, and engine-validated physical prediction during evaluation (Sec.~\ref{sec:tasks}).

\section{Data Construction Pipeline}
\label{sec:sources}
We convert long snooker broadcasts into stroke-level data in three stages: preparing source videos, organizing camera segments into stroke records, and reconstructing ball positions and trajectories. The resulting pre-strike observations and reference routes support the planning and prediction evaluation below.

\subsection{Data Preparation}
We process 175 recordings of the 2026 World Championship from the WST website, covering qualifying and main-draw play and totaling 538.43 hours and 872.97 GB. A separate Wilson--Moody YouTube edit supplies the camera-classification study. We check media integrity, retain source identities and original timestamps, and screen ASR transcripts for text and timing errors. Full source accounting and transcript-quality details appear in the supplement; segmentation below relies on visual and scoreboard evidence.
\begin{figure}[!htbp]
\centering
\includegraphics[width=\linewidth]{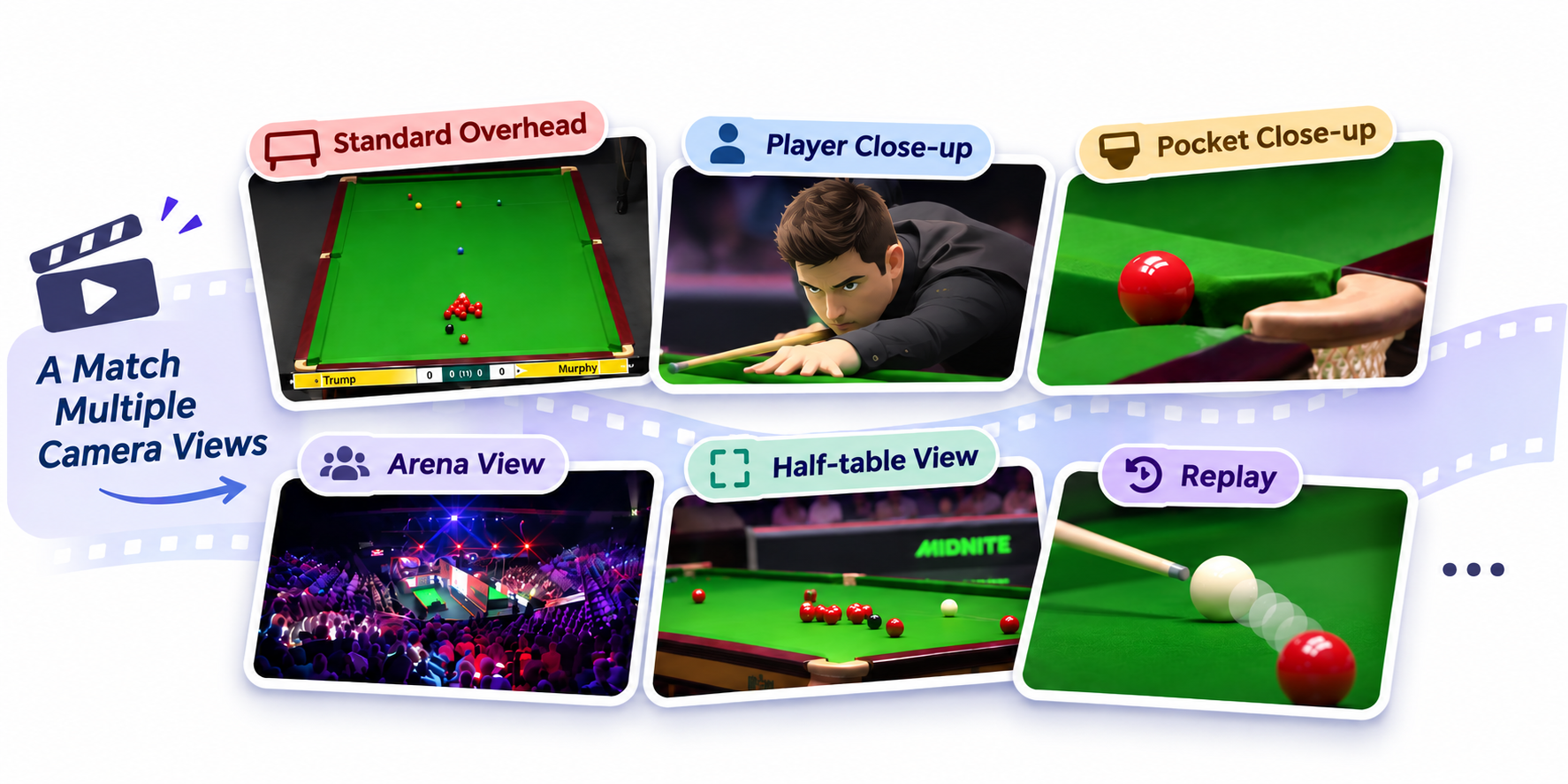}
\caption{\textbf{Broadcast camera views.} View changes and replays distribute stroke evidence across segments. Illustrative artwork, not a seven-class test sample.}
\label{fig:broadcast-views}
\end{figure}

\subsection{Match Videos to Stroke Clips}
\label{sec:video}
For multi-hour recordings (e.g., 3--4 hours), we first split play into individual games and remove intermissions. Within each game, we align broadcast camera shots with player strokes. PySceneDetect detects camera boundaries; scoreboard OCR supplies score changes and scoring visits, while static--moving--static cue-ball intervals help delimit candidate strokes. One camera shot can contain several strokes, and evidence for one stroke can span several camera shots (Fig.~\ref{fig:broadcast-views}).

We group views of the same stroke using source time, score intervals, and motion evidence, keeping replays separate from the live timeline. OCR provides alignment cues rather than determining stroke timing alone, since score updates can be delayed and unsuccessful strokes need not increase the score. Extraction prioritizes visits of at least 50 points, favoring successful attacking play.

\par\addvspace{\intextsep}
\noindent\begin{minipage}{\columnwidth}
\centering\footnotesize
\setlength{\tabcolsep}{3pt}
\begin{tabular}{@{}lrrrr@{}}\toprule
Model & Acc. & Macro F1 & Middle F1 & Other F1\\\midrule
Gemini 3.8 Flash & 96.09 & 88.25 & 57.78 & 80.77 \\
GPT-6.1 Sol & 94.87 & 87.44 & 70.00 & 73.12 \\
DeepSeek V4.1 Flash & 90.40 & 77.03 & 52.63 & 61.18 \\
Claude Sonnet 5.5 & 88.54 & 72.97 & 37.93 & 54.95 \\
\bottomrule\end{tabular}
\captionof{table}{Camera classification on 1,073 human-annotated test segments (\%). Middle and Other denote class F1 for middle-pocket and other views.}

\label{tab:camera-scores}
\end{minipage}
\par\addvspace{\intextsep}

To assess whether VLMs can automate view filtering, we evaluate seven-class camera classification against human-annotated ground truth on 1,073 test segments, using five chronologically sampled frames per query and fourteen in-context examples. Overall accuracy of 88.54\%--96.09\% (Table~\ref{tab:camera-scores}) and standard-overhead F1 of 99.56\%--100.00\% (see supplement) demonstrate strong perception. Yet middle-pocket and other-view F1 remain at 37.93\%--70.00\% and 54.95\%--80.77\%, respectively: subtle view distinctions still cause errors despite in-context examples. High aggregate accuracy therefore does not guarantee reliable automated multi-view editing.

Our pipeline uses DINO~\cite{caron2021dino} rather than a VLM to select standard-overhead views for trajectory extraction. In a separate human-labeled audit, all 160 selected overhead segments were correct (100\% precision), with one missed overhead segment, so recall was not perfect. We adopt this view-specific filter while using the seven-class study to diagnose broader broadcast understanding.

\subsection{Ball and Route Reconstruction}
\label{sec:data}
\begin{figure}[!htbp]
\centering
  \includegraphics[width=0.80\linewidth]{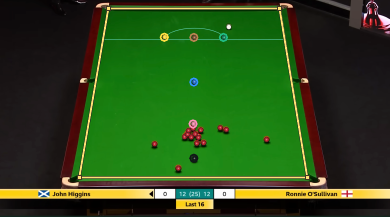}
  \caption{\textbf{Ball and table localization.} Color-matched rings identify the colored balls, whose locations anchor trajectory association; the yellow quadrilateral marks the playing-surface boundary.}
  \label{fig:ball_localization}
\end{figure}

For each stroke record, a snooker-specific YOLO detector~\cite{redmon2016yolo} trained on manually annotated images localizes the cue ball, red balls, and six colors. Table keypoints provide geometric references for mapping between image and table coordinates (Fig.~\ref{fig:ball_localization}). Ball locations and table geometry form the shared scene representation for tracking, trajectory reconstruction, and route-constraint checks.

\begin{figure}[!htbp]
\centering
\includegraphics[width=0.80\linewidth]{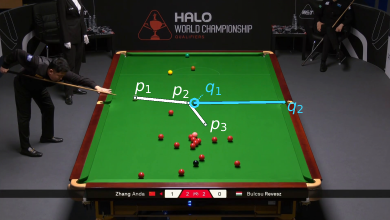}
\caption{\textbf{Reconstructed stroke.} White: cue-ball route ($p_1,p_2,p_3$). Cyan: target ball $q_1$ to pocket $q_2$. Dotted lines are label leaders; $p_2$ and $q_1$ denote different ball centers.}
\label{fig:stroke_trajectory}
\end{figure}

We initialize TAPNext++~\cite{zholus2025tapnext,tapnextpp2026implementation} from an unambiguous YOLO cue-ball detection and track every video frame within a continuous camera segment, using reverse tracking to recover earlier positions when initialization is delayed. When camera cuts or occlusions introduce intermediate gaps (as shown in Fig.~\ref{fig:overview}), the tracker resets at view boundaries to first extract known trajectory segments from live overhead views, followed by structured completion: because inter-collision motion is nearly linear, we back-solve for missing intermediate vertices (such as the cushion rebound points $p_3$ and $p_4$ in Fig.~\ref{fig:overview}) from the observed directional segments and table geometry, and then use our physical engine to infer the connecting segments. Reconstruction converts dense observations into a start, first contact, subsequent cushion events, and stop, separating the cue-ball route (labeled $p_k$ in figures, corresponding to $P_k$ in Sec.~\ref{sec:tasks}) from the target ball's potting direction (Fig.~\ref{fig:stroke_trajectory}), while keeping directly observed, reconstructed, and unresolved portions explicitly distinct.

The resulting stroke-level dataset contains 6,398 training examples from 397 games and 256 evaluation examples from 17 games (spanning 142 direct, 90 one-cushion, and 24 multi-cushion strokes). Each example pairs a pre-strike image with an event-annotated reference cue-ball trajectory; subsequent video frames are used solely to construct ground-truth references rather than supplied as model input. Crucially, 100\% of our reconstructed reference trajectories can be deterministically replayed in our physical simulator, verifying the geometric and physical consistency of the benchmark ground truth.

\section{Shot Planning and Prediction}
\label{sec:tasks}
\begin{table}[htbp]
\centering
\small
\setlength{\tabcolsep}{5pt}
\renewcommand{\arraystretch}{1.08}
\begin{tabular}{@{}lr@{}}
\toprule
\textbf{Data component} & \textbf{Count / size}\\
\midrule
WST source recordings & 175\\
Source duration & 538.43 h\\
Segmented frame groups & 1,412\\
\midrule
Frames (train / evaluation) & 397 / 17\\
Reconstructed trajectories & 6,654\\
\quad Training / evaluation (aligned with CoT) & 6,398 / 256\\
\midrule
Camera-classification test segments & 1,073\\
\bottomrule
\end{tabular}
\caption{\textbf{SnookerBench dataset statistics.} Segmented frame groups are source-indexed and include the auxiliary camera-study video. The dataset contains 6,654 reconstructed trajectories, with 6,398 training strokes aligned with expert-guided CoT rationales and 256 evaluation strokes.}
\label{tab:dataset-statistics}
\end{table}

\begin{figure*}[!t]
\centering
\includegraphics[width=0.85\textwidth]{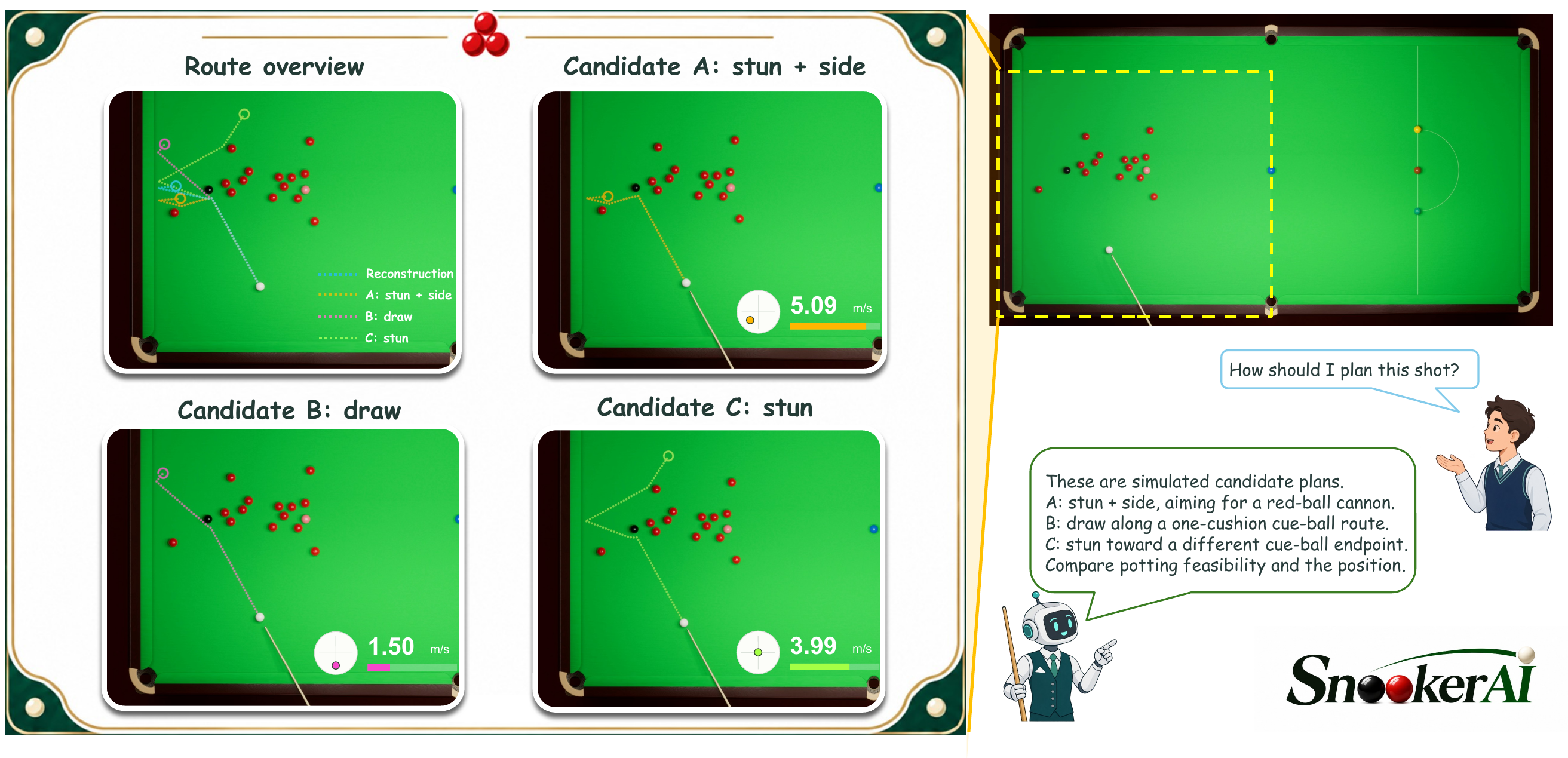}
\caption{Shot-planning alternatives in one table state, illustrating the trade-offs motivating expert-reviewed CoT supervision (Sec.~\ref{sec:rationales}). The simulated candidates and dialogue are illustrative, not evaluated model outputs.}
\label{fig:agent-coach-planning}
\end{figure*}

Planning selects a target ball and desired cue-ball destination; prediction estimates the connecting motion and its physical consistency (Fig.~\ref{fig:agent-coach-planning}). We evaluate both through a joint route response, separating visual grounding from physical forecasting.

\subsection{Task and Output}
Given a pre-strike image $I$ and legally-on ball color $c$, the model returns an event-typed route:
\begin{equation}
\hat\tau=\{(\hat P_k,\hat e_k)\}_{k=1}^{n},\qquad \hat P_k\in\mathbb R^2.
\label{eq:route-representation}
\end{equation}
Here, $P_1$ is the initial cue-ball center, $P_2$ its center at first contact (not the object-ball center), intermediate vertices mark cushions or secondary contacts, and $P_n$ is the final stop. Coordinates map from $[0,1000]$ to $1920\times1080$ image pixels; subsequent video supplies reference route $\tau$. Speed and spin are unspecified, so reference agreement does not imply a unique or optimal shot choice.

\subsection{Evaluation Metrics}
\begin{table*}[!t]
\centering
\noindent\begin{minipage}[t]{0.695\textwidth}
\vspace{0pt}
\centering
\begingroup
\definecolor{summarypurple}{HTML}{765094}
\fontsize{7.6}{9.8}\selectfont
\setlength{\tabcolsep}{1.4pt}
\renewcommand{\arraystretch}{1.18}
\sbox2{\rotatebox{60}{\strut Physical Fail $\downarrow$}}
\sbox3{Model}
\edef\modelHeaderRaise{\the\dimexpr.5\ht2-.5\ht3\relax}
\sbox0{%
\begin{tabular}{@{}p{1.10in}*{10}{>{\centering\arraybackslash}p{0.315in}}@{}}
\toprule
 & \multicolumn{1}{>{\columncolor{snookergreen!9}[-1pt][-1pt]}c}{State} & \multicolumn{2}{>{\columncolor{snookergreen!9}[-1pt][-1pt]}c}{Planning} & \multicolumn{6}{>{\columncolor{evidenceblue!8}[-1pt][-1pt]}c}{Prediction} & \multicolumn{1}{c}{Condition}\\
\cmidrule(lr){2-2}\cmidrule(lr){3-4}\cmidrule(lr){5-10}\cmidrule(lr){11-11}
 & & \multicolumn{2}{c}{} & \multicolumn{2}{>{\columncolor{evidenceblue!8}[-1pt][-1pt]}c}{Trajectory} & \multicolumn{4}{>{\columncolor{summarypurple!8}[-1pt][-1pt]}c}{Physics} & \\
\cmidrule(lr){5-6}\cmidrule(lr){7-10}
\makebox[1.10in][c]{\raisebox{\modelHeaderRaise}{Model}} & \makebox[0.315in][c]{\rotatebox{60}{\strut $P_1$ MAE $\downarrow$}} & \makebox[0.315in][c]{\rotatebox{60}{\strut $P_2$ MAE $\downarrow$}} & \makebox[0.315in][c]{\rotatebox{60}{\strut Stop MAE $\downarrow$}} & \makebox[0.315in][c]{\rotatebox{60}{\strut Chamfer $\downarrow$}} & \makebox[0.315in][c]{\rotatebox{60}{\strut Fr\'echet $\downarrow$}} & \makebox[0.315in][c]{\rotatebox{60}{\strut Contact $\uparrow$}} & \makebox[0.315in][c]{\rotatebox{60}{\strut Cushion $\uparrow$}} & \makebox[0.315in][c]{\rotatebox{60}{\strut Physical Fail $\downarrow$}} & \makebox[0.315in][c]{\rotatebox{60}{\strut Pred. Pass $\uparrow$}} & \makebox[0.315in][c]{\rotatebox{60}{\strut Pass $\uparrow$}} \\
\midrule
\rowcolor{black!3}
Human (3 experts) & 2.65 & 12.79 & 89.14 & 35.36 & 173.80 & 61.9 & 87.1 & 41.0 & 40.7 & 39.4 \\
\addlinespace[3pt]
\rowcolor{snookergreen!8}
\multicolumn{11}{l}{\textcolor{snookergreen}{\textit{Flagship Models}}}\\
Gemini 4 Argon & 1.40 & \underline{19.62} & \cellcolor{snookergreen!15}\textbf{118.19} & \underline{48.44} & \cellcolor{snookergreen!15}\textbf{226.04} & \cellcolor{snookergreen!15}\textbf{89.9} & 81.5 & \cellcolor{snookergreen!15}\textbf{14.1} & 45.3 & \underline{30.4} \\
Claude Opus 5.5 & \underline{0.88} & 23.09 & 126.93 & \cellcolor{snookergreen!15}\textbf{48.18} & \underline{235.24} & 80.6 & \underline{93.3} & \underline{18.5} & 39.0 & 30.0 \\
GPT-6 Astra & \cellcolor{snookergreen!15}\textbf{0.75} & 23.29 & \underline{124.99} & 48.97 & 240.96 & 78.9 & 80.0 & 21.9 & \cellcolor{snookergreen!15}\textbf{48.4} & 29.5 \\
Qwen4 Max & 0.99 & 26.96 & 139.16 & 52.62 & 255.68 & 79.4 & 83.9 & 20.3 & 32.7 & 20.9 \\
\addlinespace[3pt]
\rowcolor{evidenceblue!8}
\multicolumn{11}{l}{\textcolor{evidenceblue}{\textit{Flash / Efficient Models}}}\\
GPT-6.1 Sol & 1.37 & \cellcolor{snookergreen!15}\textbf{18.57} & 132.21 & 50.71 & 251.03 & \underline{81.0} & 90.5 & 19.1 & \underline{47.7} & \cellcolor{snookergreen!15}\textbf{33.5} \\
Gemini 3.8 Flash & 1.28 & 20.30 & 128.59 & 53.99 & 253.22 & 76.1 & \cellcolor{snookergreen!15}\textbf{98.8} & 25.0 & 39.2 & 26.1 \\
DeepSeek V4.1 Flash & 6.07 & 30.68 & 140.77 & 60.32 & 270.54 & 35.6 & 78.6 & 64.1 & 19.5 & 16.7 \\
Claude Sonnet 5.5 & 26.79 & 68.65 & 163.62 & 102.64 & 324.23 & 29.1 & 53.7 & 71.5 & 18.9 & 8.2 \\
\addlinespace[3pt]
\rowcolor{summarypurple!8}
\multicolumn{11}{l}{\textcolor{summarypurple}{\textit{Open-weight Models}}}\\
Qwen3.5-9B (base)$^{\dagger}$ & 84.21 & 39.82 & 197.58 & 131.46 & 465.85 & 0.8 & 50.0 & 93.8 & 16.7 & 0.0 \\
Qwen3.8-27B (base) & 24.81 & 44.55 & 159.30 & 77.50 & 310.34 & 34.4 & 67.9 & 67.6 & 21.9 & 11.7 \\
\textbf{Qwen3.8-27B-expert} & 1.15 & 37.75 & 162.07 & 72.60 & 305.08 & 52.6 & 75.9 & 49.0 & 23.7 & 17.9 \\
\addlinespace[3pt]
\bottomrule
\end{tabular}}
\usebox0\llap{\raisebox{-\dp0}[0pt][0pt]{\makebox[\wd0][l]{\hspace*{\dimexpr1.10in+\tabcolsep\relax}\rule{0.45pt}{\dimexpr\ht0+\dp0\relax}}}}
\endgroup

\end{minipage}\hfill
\begin{minipage}[t]{0.295\textwidth}
\vspace{0pt}
\centering
\includegraphics[width=0.94\linewidth]{figures/snookerbench_title_wordmark.pdf}\par
\vspace{3pt}
\includegraphics[width=\linewidth]{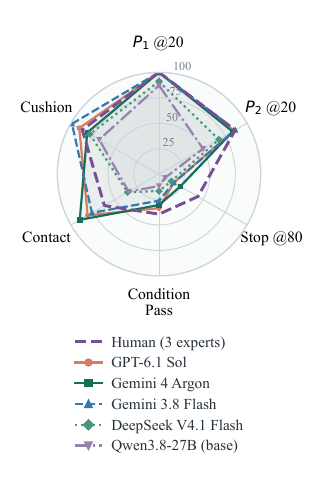}
\end{minipage}

\caption{\textbf{SnookerBench main leaderboard.} Evaluation across 256 strokes from 17 games; errors in pixels and rates in percent. \textbf{Left:} Green bold shading marks the best model result per column; underlining marks the second-best. The bold -expert row (CoT SFT) reports the thinking-enabled repeat (both runs in the supplement) ($^{\dagger}$9B base: 16/256 valid responses with thinking). \textbf{Right:} Percentage radar comparison of representative models and the three-expert aggregate.}
\label{tab:trajectory-main}
\end{table*}

\label{sec:acceptance}
\label{sec:prediction-pass}
\begingroup
\setlength{\abovedisplayskip}{3pt plus 1pt minus 1pt}
\setlength{\belowdisplayskip}{3pt plus 1pt minus 1pt}
\setlength{\abovedisplayshortskip}{0pt}
\setlength{\belowdisplayshortskip}{3pt plus 1pt minus 1pt}
\textbf{Endpoint grounding.} For $u\in\{P_1,P_2,P_{\rm stop}\}$, we average per-stroke coordinate MAE over available predictions and compute threshold accuracy over all $N$ inputs:
\begin{equation}
\begin{aligned}
\mathrm{MAE}_i(u)&=\tfrac12\|\hat u_i-u_i\|_1,\\
\mathrm{Acc}_{@r}(u)&=\frac{100}{N}\sum_{i=1}^{N}\mathbb I[\|\hat u_i-u_i\|_2\le r].
\end{aligned}
\label{eq:endpoint-metrics}
\end{equation}
$P_1$ measures perception; $P_2$ and Stop measure planning reference agreement. Thresholds are 20 pixels for $P_1/P_2$ and 80 for Stop. Missing predictions are non-hits; reference disagreement alone does not invalidate an alternative legal plan.

\textbf{Route prediction.} We resample each complete polyline into $K=64$ equal-arc-length points, $\hat S=(\hat s_a)$ and $S=(s_b)$, to compare routes with different vertex counts:
\begin{equation}
\begin{aligned}
D_{\rm C}(\hat S,S)&=\frac{1}{2K}\Bigl(\sum_a\min_b\|\hat s_a-s_b\|_2\\
&\hspace{30pt}+\sum_b\min_a\|s_b-\hat s_a\|_2\Bigr),\\
D_{\rm F}(\hat S,S)&=\min_{\pi\in\Pi_K}\max_{(a,b)\in\pi}\|\hat s_a-s_b\|_2.
\end{aligned}
\label{eq:route-distances}
\end{equation}
Here $\Pi_K$ contains monotone order-preserving couplings. Chamfer measures spatial proximity, while discrete Fr\'echet penalizes ordering mismatch and worst-case deviation.

\textbf{Physical validation.} On a $1000\times2000$ canonical table, our engine checks containment, first-contact geometry (contact envelope, incidence, and earlier blockers), and declared cushion rebounds (rail proximity and incoming/outgoing directions). Contact/Cushion report passes over assessable checks. Let $V$ contain valid routes with at least one decidable check and $F\subseteq V$ those with any explicit violation:
\begin{equation}
\mathrm{PhysicalFail}=100\,|F|/|V|.
\label{eq:physical-failure}
\end{equation}
Undecidable checks are neither passes nor failures; geometry checks do not certify complete dynamics.

\textbf{Conditional success.} To separate target-choice differences from post-contact prediction errors, we score model $m$ on its first-contact-aligned subset:
\begin{equation}
\begin{aligned}
E_m&=\{i:\|\hat P_{2,i}-P_{2,i}\|_2\le20\text{ px}\},\\
\mathrm{PredPass}&=100\frac{|J_m|}{|E_m|},\quad
\mathrm{Pass}_{\rm cond}=100\frac{|A_m|}{|E_m|}.
\end{aligned}
\label{eq:conditional-passes}
\end{equation}
Here $J_m\subseteq E_m$ passes independent physical-geometry checks without reference-stop or departure similarity; $A_m\subseteq E_m$ passes physical and reference-agreement screens, including start error $\le10$ pixels, stop RMSE $\le200$ pixels, departure error $\le60^\circ$, and event conditions. Full-cohort pass is $100|A_m|/N$. Detailed tolerances and missing-evidence handling are in the supplement.

\endgroup

\subsection{Expert-Guided CoT}
\label{sec:rationales}
Figure~\ref{fig:agent-coach-planning} motivates reasoning that links physical interactions to subsequent play. With no easy direct position on a red, A aims to knock a red closer to a pocket for easier potting; B seeks a direct leave but leaves a longer, harder shot on a red near the bottom cushion; C plans a cannon to prepare the red above-right of the black. Their relative value depends on the layout and tactical objective.

\begin{samepage}
To teach these connections, we pair training trajectories with coaching chain-of-thought (CoT)~\cite{wei2022cot} rationales generated by Gemini 4 Argon under expert guidance. Explanations read the layout, infer first-contact geometry, trace contact/cushion motion, and relate it to subsequent play. The CoT data are reviewed by three human experts. Reference routes and continuation evidence construct supervision only; student inference receives the pre-strike image and task prompt.

\end{samepage}
\begin{snookerbox}[title={Teacher CoT Prompt (Condensed)},fonttitle=\small\bfseries,colbacktitle=snookergreen,coltitle=white,fontupper=\footnotesize,boxrule=0.5pt,arc=1.5mm,left=2mm,right=2mm,top=1mm,bottom=1mm]
Explain the recorded shot using the pre-strike image and teacher-only shot evidence.\par
\textbf{1. Read the layout:} locate the cue ball and relevant object balls.\par
\textbf{2. Explain the pot:} infer first-contact geometry from the object-ball potting line.\par
\textbf{3. Trace the leave:} explain supported contacts, cushions, and the stopping region in order.\par
\textbf{4. Connect future play:} explain targets and angles for the next two shots; mark unsupported details as unknown.\par
Do not invent spin, power, or guaranteed pots. Record uncertainty and conflicts separately.
\end{snookerbox}

\section{Evaluation}
\label{sec:evaluation}
\subsection{Main Benchmark Evaluation}
We evaluate model configurations on 256 strokes from 17 games using shared pre-strike images, reference routes, and scoring rules, and compare them with an aggregate of three semi-professional snooker experts (Table~\ref{tab:trajectory-main}). Metric definitions are given in Sec.~\ref{sec:tasks}; counts and inference configurations are detailed in the supplement.

\paragraph{Visual localization and planning reference agreement.} Accurate localization of visible positions does not guarantee accurate future-position estimates. GPT-6 Astra achieves 0.75 pixels MAE for the cue-ball start, and leading models attain first-contact MAE of 18.57--26.96 pixels. Yet the best model stopping MAE remains 118.19 pixels, above the expert aggregate's 89.14 pixels.

\paragraph{Whole-route prediction and physical checks.} Gemini 4 Argon achieves the lowest model Fr\'echet distance (226.04 pixels), while Claude Opus 5.5 achieves the lowest model Chamfer distance (48.18 pixels); both exceed the expert aggregate's 173.80 and 35.36 pixels, respectively. GPT-6 Astra leads Prediction Pass on contact-eligible strokes (48.4\%), and GPT-6.1 Sol leads model Condition Pass (33.5\%, versus 39.4\% for experts). Both rates use model-specific contact-eligible subsets and should be read alongside the denominators in the supplement.

\subsection{Complexity and Error Analysis}
\label{sec:complexity}
\begin{table}[!htbp]\centering\footnotesize
\caption{\textbf{Complexity stratification vs.\ SOTA models.} Stop MAE and discrete Fr\'echet distance (pixels, $\downarrow$) across reference cushion strata ($n=142, 90, 24$). Full cohort breakdowns are in the supplement.}
\label{tab:complexity}
\setlength{\tabcolsep}{2.6pt}
\begin{tabular}{@{}lrrrrrr@{}}\toprule
 & \multicolumn{2}{c}{0 Cush.\ ($142$)} & \multicolumn{2}{c}{1 Cush.\ ($90$)} & \multicolumn{2}{c}{$\geq2$ Cush.\ ($24$)} \\
\cmidrule(lr){2-3}\cmidrule(lr){4-5}\cmidrule(lr){6-7}
Model & Stop & Fr\'ec. & Stop & Fr\'ec. & Stop & Fr\'ec. \\
\midrule
\rowcolor{black!3}
Human (3 experts) & 84.3 & 146.2 & 84.7 & 184.4 & 134.6 & 297.4 \\
\midrule
Gemini 4 Argon & \underline{109.4} & 189.0 & \textbf{117.1} & \textbf{239.3} & \textbf{174.4} & \textbf{395.1} \\
GPT-6 Astra & \textbf{108.5} & \underline{180.4} & \underline{132.3} & 285.7 & 195.3 & 431.3 \\
Claude Opus 5.5 & 112.1 & \textbf{178.4} & 134.1 & \underline{277.9} & \underline{187.8} & \underline{411.0} \\
GPT-6.1 Sol & 117.3 & 193.1 & 139.1 & 294.3 & 194.4 & 431.5 \\
\midrule
\textbf{27B SFT-CoT} & 150.1 & 265.9 & 172.0 & 340.8 & 195.9 & 404.2 \\
\bottomrule\end{tabular}
\end{table}

We stratify strokes by reference cushion count: 142 zero-cushion, 90 one-cushion, and 24 multi-cushion cases. Gemini 4 Argon's Fr\'echet distance rises from 189.0 pixels on zero-cushion routes to 395.1 on multi-cushion routes; SFT-CoT scores 265.9 and 404.2 pixels, respectively (Table~\ref{tab:complexity}). These observational strata, especially the small multi-cushion subset, do not establish causal effects or overall rankings.

Per-stroke audits reveal two observable problems: omitted reference cushion events, such as GPT-6.1 Sol under-declaring cushions on 68/90 one-cushion and 24/24 multi-cushion routes; and declared contact points or rebound directions that violate the engine's necessary geometric checks. These checks do not fully recover spin, speed, or friction, nor do they establish that every alternative plan disagreeing with the reference is infeasible.

\subsection{Supervised Adaptation and Route Distributions}
\label{sec:direct-sft}
\begin{table}[!htbp]\centering\footnotesize
\caption{\textbf{Thinking-enabled 27B comparison.} Errors use completed routes (pixels); Pred/Cond use each model's contact-eligible subset (\%). $P_2$@20 uses all 256 inputs.}
\label{tab:sft-comparison}
\setlength{\tabcolsep}{3pt}
\begin{tabular}{@{}lrrrrrr@{}}\toprule
 & Final & $P_2$@20$\uparrow$ & Stop$\downarrow$ & Fr\'ec.$\downarrow$ & Pred$\uparrow$ & Cond$\uparrow$\\\midrule
Base & 256 & 50.0 & \textbf{159.3} & 310.3 & 21.9 & 11.7\\
Point SFT & 217 & 56.6 & 163.5 & \textbf{302.2} & \textbf{27.6} & \textbf{17.9}\\
Expert & 255 & \textbf{67.6} & 162.1 & 305.1 & 23.7 & \textbf{17.9}\\
\bottomrule\end{tabular}
\end{table}

\paragraph{Supervision and training cost.} We independently adapt Qwen3.8-27B using coordinate/event answers from 6,398 strokes (point SFT) or reviewed CoT and answers from 3,283 strokes (expert). Both use language-layer LoRA (rank 16, scaling 32), frozen base/vision weights, and BF16 FSDP on eight accelerators. Training uses AdamW ($2\!\times\!10^{-5}$ learning rate), 5\% warmup, cosine decay, global/microbatch 32/1, and two epochs. Point SFT/expert require 398/204 updates over 110.0/62.5 minutes between first and last TensorBoard loss records, excluding initialization and final saving.

\begin{figure}[!htbp]
\centering
\includegraphics[width=\columnwidth]{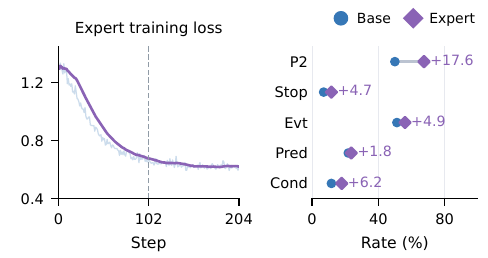}
\caption{\textbf{Expert-supervised SFT.} Left: token cross-entropy over 204 updates (raw values and trailing 20-step mean); dashed line: epoch boundary. Right: base-to-expert changes in percentage points, both with thinking. P2: @20; Stop: @80; Evt: event order; Pred/Cond: conditional Prediction/Condition Pass.}
\label{fig:sft-diagnostics}
\end{figure}

\paragraph{Training loss versus inference.} Point SFT disables thinking during training, but \emph{both adapted models are evaluated with thinking enabled} in Table~\ref{tab:sft-comparison}. Expert supervises token cross-entropy over explanations and answers, not coordinate regression; its loss falls from 1.30 to 0.61 (Fig.~\ref{fig:sft-diagnostics}). The latest point-SFT run uses a concise-reasoning prompt and 4,096 total generation tokens, versus 16,384 for expert and 32,768 for the base. Data size, prompts, and budgets differ; this compares complete configurations rather than isolating a causal CoT effect.

\paragraph{Contact planning improves more than route prediction.} Expert raises $P_2$@20 from 50.0\% to 67.6\% (+17.6 points), reducing $P_2$ MAE from 44.5 to 37.7 pixels. Prediction/Condition Pass rise from 21.9\%/11.7\% to 23.7\%/17.9\%, but Stop MAE worsens (159.3 to 162.1 pixels) and Fr\'echet distance improves by only 1.7\%. First-contact agreement improves without comparable whole-route gains; these results do not establish a pretraining cause.

\paragraph{Conditional rates need their denominators.} Point SFT completes 217 routes, with 39 generation-limit truncations; expert completes 255. Their approximately 17.9\% Condition Pass corresponds to 26/145 and 31/173: equal conditional rates do not imply equal full-cohort pass counts. Matched-sample analyses are provided in the supplement.

\paragraph{Matched strokes separate coverage from prediction.} On the 121 strokes contact-eligible for both SFT configurations, point SFT and expert pass Prediction on 37 and 29 strokes, and Condition on 24 and 21. Expert's higher full-cohort contact accuracy therefore does not imply uniformly better physics after target alignment. This comparison fixes the evaluated strokes, but not training-set size, prompts, or generation budgets; it cannot isolate a causal CoT effect.

\begin{figure}[!t]
\centering
\includegraphics[width=\columnwidth]{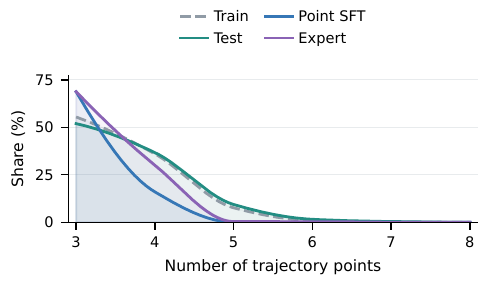}
\caption{\textbf{Trajectory-length distributions.} Train: 6,398 references; test and each thinking-enabled SFT: 256 inputs. Curves are shape-preserving interpolations of discrete frequencies, not density estimates. Missing final routes (point SFT: 39; expert: 1) remain in the denominator.}
\label{fig:point-distribution}
\end{figure}

\paragraph{A short-route bias persists.} Three-point references account for 55.4\% of training and 52.0\% of test strokes; references with at least five points account for 8.5\% and 11.3\%, respectively (Fig.~\ref{fig:point-distribution}). Point SFT and expert each produce 176 three-point routes, representing 81.1\% and 69.0\% of their completed outputs. Point SFT produces no routes with five or more points and expert produces only two, versus 29 test references. Endpoint averages can therefore conceal missing intermediate events. Point count measures event-representation length, not video duration or continuous path length.

Shorter routes can be valid alternatives, so we jointly assess contact agreement, event complexity, and physics rather than equating more points with better predictions. Results reflect single training runs on a development-exposed evaluation set. Further methodological analyses of inference settings and matched samples, aimed at better exploiting the available data, are provided in the supplement.

\section{Limitations and Outlook}
Our benchmark has three limitations. First, a pre-strike image does not fully reveal cue speed or spin, so the same ball layout can produce different trajectories; disagreement with the recorded route need not imply a physics error. We also use one endpoint for both the intended cue-ball destination and its predicted stopping position, without evaluating these abilities separately. Second, regarding data coverage, camera classification is currently evaluated on a single match, and stroke extraction prioritizes 50+ scoring visits (favoring attacking play). Third, while gating on $P_2$ improves comparability with recorded play, a recorded trajectory represents one realized outcome rather than the sole optimal plan. In future work, we plan to develop a simulation-grounded shot-value scorer that jointly evaluates pot feasibility, execution margin, cue-ball leave quality, and offensive/defensive value across alternative valid plans.

\section{Conclusion}
SnookerBench converts broadcast video into stroke-level planning and prediction evaluation. Models localize visible balls precisely but exhibit substantial route deviation and engine-detectable physical violations. Thinking-enabled CoT SFT improves first-contact agreement but yields mixed route and stopping results, motivating separate assessment of planning and physical prediction. Future work will expand physical-interaction supervision and simulation-based evaluation of alternative strategies.

We release the pipeline, evaluation code, training recipes, annotations, and two 27B checkpoints (links on the first page). Match videos are not redistributed; users rebuild the benchmark images from their own copies.

\clearpage
\section*{LLM Usage Statement}
Generative AI tools were used to assist with organizing research records, drafting this manuscript, and preparing code. Teacher-generated textual rationales were also prepared for a training subset.
{\small\bibliographystyle{ieeenat_fullname}\bibliography{references,supplementary_references}}
\clearpage
\appendix
\setcounter{table}{0}\setcounter{figure}{0}\setcounter{equation}{0}
\renewcommand{\thetable}{S\arabic{table}}
\renewcommand{\thefigure}{S\arabic{figure}}
\renewcommand{\theequation}{S\arabic{equation}}
\twocolumn[{\centering{\Large\bf Supplementary Material}\par\vspace{1.2em}}]
This supplementary material follows the main paper's pipeline. Sections A--C expand data construction; D specifies metrics and the engine; E describes expert-guided rationales; F--H add benchmark, supervised-adaptation, and exploratory RL analyses; I summarizes reproducibility and release scope. Supplementary tables, figures, and equations use independent S-prefixed numbering.

\section{Data Preparation and Provenance}\label{supp:data}
This section expands the data-preparation stage of the main paper. A snooker \emph{frame} is one game, a camera segment is a continuous view, and a stroke can span several camera segments. We distinguish source recordings, exported parts, source-indexed frame groups, and reconstructed strokes rather than adding incompatible units.

\begin{table}[t]\centering\small
\begin{tabular}{lrrr}\toprule
Media scope & Files & Hours & GB\\\midrule
WST inventory & 206 & 583.13 & 950.34\\
Selected WST sources & 175 & 538.43 & 872.97\\
Derived WST frame parts & 1,459 & 523.21 & 914.57\\
YouTube frame clips & 17 & 4.31 & 2.96\\\bottomrule
\end{tabular}
\caption{Corpus scope at the archived acquisition audit. GB denotes $10^9$ bytes of the listed media, not additional disk allocation. Source and derived rows overlap and must not be added. Frame parts are not necessarily complete physical frames.}
\label{tab:corpus}\end{table}

\begin{table}[htbp]\centering\small
\caption{Supervision and evaluation units. Rationale pairs are a subset of training trajectories, not additional examples. Source-indexed groups and retained physical games have different scopes.}
\label{tab:supp-data}
\begin{tabular}{@{}lr@{}}\toprule
Unit & Count\\\midrule
Source-indexed frame groups & 1,412\\
Exported parts (all sources) & 1,476\\
Retained games: train / test & 397 / 17\\
Reconstructed strokes: train / test & 6,398 / 256\\
Expert-reviewed rationale pairs & 3,283\\
Camera segments: development / test & 314 / 1,073\\\bottomrule
\end{tabular}\end{table}
The complete WST inventory contains 206 recordings; the 175 selected sources total 538.43 hours. Derived frame files overlap their sources, so neither duration nor storage should be summed across these rows. In the combined manifest, 64 groups have A/B parts; the 1,412 groups are not an independently verified cross-source count of unique games. The 397/17 games retained for trajectory training/evaluation represent a later selection stage.

\subsection{Acquisition Checks and Transcript Repair}
File availability and usable supervision are separate checks. All 206 inventory videos passed container probing; nine recovered videos were integrated with recorded hash checks and 27 decoding samples. These checks do not certify every decoded frame. Original files and transcript versions are preserved so downstream labels can be traced to the exact media.

The inherited transcripts require repair before they can support temporal grounding. The saved audit flags 123 unique items for text or timing review, including repetitive output and subtitles extending beyond the video. These are screening flags, not a measured ASR error rate. Platform captions are also automatic and are not human reference transcripts.

The prepared repair workflow uses voice-activity detection, chunked Whisper large-v3 transcription, word timestamps, and checks for repetition and out-of-range timing. It must preserve the original video clock, distinguish commentary from referee speech, and permit empty output when no speech is present. The latest verified record contains a successful audio probe but a subsequently cancelled 79-video rerun; we do not claim that all transcripts were repaired. Visual frame segmentation does not depend on assuming those transcripts are correct.

\subsection{Frame Splitting and Intermission Removal}
A source session spans multiple physical frames and may include breaks. The processing pipeline combines scoreboard observations with visual evidence to propose frame boundaries, retain opening context, and identify intermissions. Each exported part preserves its source interval and frame-group identity; removing a break must not erase the mapping to the source clock.

The final conservative policy removes only continuously supported intermission cores of at least 600 seconds after boundary protection. Sixty-four cores totaling 14.984 hours were removed, while 188 short or uncertain candidates were retained. The combined WST and YouTube manifest contains 1,476 parts in 1,412 source-indexed frame groups, totaling 527.52 hours. These groups are not independently verified unique games across all sources. Automatic completion and file checks do not establish that every boundary is exact or every break has been removed.

\subsection{Score Timelines and Frame-Level Labels}
The unit of organization is a physical frame, with time intervals for changes within it. Scoreboard OCR provides score observations and, where visible, the player-to-act indicator. We use these to propose scoring visits: consecutive scoring during one turn, rather than a player's cumulative frame score. Current trajectory extraction prioritizes candidate visits of at least 50 points. Raw readings, corrections, source times, and unresolved jumps should remain separately recoverable.

Score constancy is not a defensive label: it can also reflect a missed pot, delayed scoreboard update, occlusion, or a foul-related transition. A single OCR error can persist through caching and cause a valid visit to be rejected. In an audited example, the true sequence $67\!\rightarrow\!74\!\rightarrow\!75\!\rightarrow\!82$ was read as $67\!\rightarrow\!14\!\rightarrow\!15\!\rightarrow\!82$, which induced an apparent score regression and subsequent jump.

Our annotation design therefore separates observed score events from interpretations such as a safety exchange or an attempt to lay a snooker. When the deficit exceeds the points available from the remaining balls, the trailing player may seek foul points through snookers~\cite{wpbsa2024rules}; this score state does not prove the intention of any particular stroke. It requires the remaining-ball and legal-phase evidence, not OCR alone. Frame-level records should contain interval labels and uncertainty, rather than forcing an entire frame into one tactical class.
The OCR manifest records 548,957 sampled observations, including 438,218 with frame-score readings. These repeated observations are neither human ground truth nor counts of strokes or pots. Prioritizing scoring visits biases the reconstructed dataset toward attacking play; it does not cover all safety and snooker-setting situations.

\section{Camera Understanding and View Filtering}\label{supp:camera}
This study tests whether VLMs can replace camera-view decisions inside the pipeline; it is not an end-to-end evaluation of several-hour video understanding. Each query contains five chronologically sampled frames from one segment and fourteen labeled in-context examples, and predicts one of seven camera classes. The 314 development and 1,073 test segments come from the same match, so this experiment does not establish cross-tournament or cross-broadcaster generalization.

The camera study uses human-assigned labels. Annotation provenance distinguishes model suggestions from independent review: an earlier overhead-filter audit contained 382 subsequently bulk-accepted suggestions, which are not independent ground truth for that filter merely because of a label-field name. The seven-class study uses a later label revision; the earlier filter audit and camera results are not pooled into one independent validation set.

\begin{table}[t]\centering\footnotesize
\setlength{\tabcolsep}{3pt}
\begin{tabular}{lrrrr}\toprule
Class & Gemini & GPT & DS & Claude\\\midrule
Standard overhead & 99.89 & 100.00 & 99.78 & 99.56 \\
Zoomed overhead & 96.77 & 98.41 & 87.88 & 85.25 \\
Player close-up & 99.13 & 98.79 & 99.31 & 98.42 \\
Left-corner view & 92.31 & 86.29 & 73.41 & 70.83 \\
Right-corner view & 91.08 & 85.45 & 65.00 & 63.85 \\
Middle-pocket & 57.78 & 70.00 & 52.63 & 37.93 \\
Other view & 80.77 & 73.12 & 61.18 & 54.95 \\
\bottomrule\end{tabular}
\caption{Seven-class camera F1 (\%). Model order and configurations match the main camera table; DS denotes DeepSeek.}

\label{tab:camera-full}
\end{table}

Class F1 is $2TP/(N_{\rm reference}+N_{\rm predicted})$, and macro-F1 weights the seven classes equally. All 1,073 segments have final outputs. Overall accuracy is 88.54\%--96.09\%, with standard-overhead F1 of 99.56\%--100.00\%; middle-pocket and other-view F1 remain 37.93\%--70.00\% and 54.95\%--80.77\%, respectively. High aggregate scores therefore do not guarantee that automatic editing preserves and joins every relevant view correctly.

\begin{table}[ht]\centering\small
\begin{tabular}{lrrrr}\toprule
Reference $\rightarrow$ prediction & Gem. & GPT & DS & Cl.\\\midrule
Right corner $\rightarrow$ left corner & 10 & 23 & 50 & 35\\
Left corner $\rightarrow$ right corner & 0 & 2 & 11 & 23\\
Other $\rightarrow$ middle pocket & 8 & 8 & 11 & 17\\
Right corner $\rightarrow$ middle pocket & 8 & 1 & 0 & 11\\\bottomrule
\end{tabular}
\caption{Selected fixed-test confusion counts. Gem., DS and Cl. denote the Gemini, DeepSeek and Claude configurations in the main camera table.}
\end{table}
Corner labels follow example-based camera geometry rather than literal screen left/right; similar compositions and partial pocket views remain confusable. Fourteen in-context examples do not eliminate these errors, but this study does not isolate the causal effect of context count. Saved API responses include operational retries after truncation and different reasoning budgets; classification accuracy is not first-response format accuracy.

The production pipeline uses a dedicated DINO filter to select standard-overhead views and retains ambiguous segments for verification. In its archived local audit, all 160 selected segments were correct and one positive was missed: 100\% precision and recall $160/161$ on that audit. This supports the operational choice of a specialized filter, not a guarantee of error-free filtering across all matches.

\section{From Camera Segments to Stroke Trajectories}\label{supp:tracking}
Camera cuts are not stroke boundaries. PySceneDetect proposes camera segments, while score timelines and static--moving--static evidence propose stroke intervals; adjacent views belonging to one stroke are associated by source time. Replays retain a separate temporal relationship rather than becoming new strokes, and cross-view association does not concatenate two viewpoints into one pixel coordinate system.

\subsection{Localization, Tracking, and Event Reconstruction}
In the point-tracking branch, we initialize TAPNext++ 512~\cite{tapnextpp2026implementation} with a unique above-threshold YOLO cue-ball candidate inside the table; ambiguous initialization is deferred. Once initialized, the tracker runs on every frame without truncating motion when a frame-level detection is missed. If initialization occurs after the beginning of a camera segment, earlier positions are recovered by tracking the preceding images in reverse, before reinitializing the forward state. Tracking resets at camera boundaries and retains source timestamps and visibility flags so that low-visibility model estimates remain identifiable.

Stroke extraction requires semantic events rather than polyline vertices alone. Static--moving--static intervals provide candidate stroke boundaries; event reconstruction then distinguishes the pre-strike cue-ball centre, first contact, subsequent rebounds, and stopping position. Our qualifying-video extraction branch also uses frame-level YOLO association and local ball-contour recovery to supply measurements for this reconstruction stage. The resulting stroke representation is distinct from raw point-tracker output: the cue-ball route is represented separately from the target ball and its potting direction. We store dense observations separately from event nodes so that a gap boundary or localization jitter is not labelled as a collision merely because it creates a polyline vertex.

Direct observations, reconstructed segments, and unresolved gaps must remain distinguishable. Completing coordinates does not make a route independently verified. The obstructed Wilson--Moody processing study illustrates this distinction: its recorded first batch produced 173 candidates in eight delivered frame reports, of which 55 passed programmatic completeness checks. These counts are neither precision nor recall. Another frame's delivery was blocked because an input image occurred after the strike.

Scoreboard errors can also remove valid visits before tracking begins. In a separate audit, isolated digit errors propagated through caching and monotonic-score checks, causing entire visits to be rejected. Therefore, an unselected segment does not imply that no scoring action occurred.
The annotation representation links source time, frame/stroke identity, table calibration, ball centers, dense tracks, sparse events, and visibility. YOLO training uses human ball annotations; the cue-ball center and object-ball centers are stored separately. The first-contact point denotes the cue-ball center at impact, not the struck object ball center, a distinction that directly affects $P_2$ error and contact-envelope validation.

Post-strike footage can construct reference trajectories, but evaluation inputs contain only the pre-strike image and legally-on color. Later observations used for labels are kept separate from student inputs to avoid future-information leakage. Audits check both image timing and reference completeness: completing a route neither validates a supposedly pre-strike input nor independently verifies its physical accuracy.

\section{Evaluation Definitions and Engine Scope}\label{supp:metrics}
The benchmark separates visual state, planning reference agreement, and physical prediction. $P_1$ evaluates current-position localization; $P_2$ and the stopping point measure agreement with recorded choices; whole-route distances and engine checks evaluate prediction. A single pre-strike image does not uniquely determine speed, spin, or optimal strategy, so reference disagreement does not automatically invalidate an alternative shot choice.

Models return full-image coordinates normalized to 0--1000 and event types; distance metrics are computed after conversion to the original $1920\times1080$ image pixels. Mean distances over valid outputs and threshold accuracies over all 256 inputs are reported separately; absent final routes never count as successes. Training rewards using post-contact paths or other normalizations are not numerically interchangeable with these distances.

\subsection{Endpoint and Route Metrics}
To separate static visual perception from alignment with demonstrated shot choices, we evaluate three key endpoints $u\in\{P_1,P_2,P_{\mathrm{stop}}\}$ (where $P_{\mathrm{stop}}$ denotes the route endpoint) using per-endpoint coordinate MAE and Euclidean threshold accuracy $\mathrm{Acc}_{@r}$ across $N$ evaluation strokes:
\begin{equation}
\begin{aligned}
\mathrm{MAE}(u) &= \frac{1}{2}\bigl(|\hat{x}_u-x_u|+|\hat{y}_u-y_u|\bigr),\\
\mathrm{Acc}_{@r}(u) &= \frac{100}{N}\sum_{i=1}^{N}\mathbb{I}\!\left(\|\hat{u}^{(i)}-u^{(i)}\|_2 \le r\right).
\end{aligned}
\end{equation}
In the main leaderboard, $P_1$ MAE and radar metric $P_1$@20 ($r=20\text{ px}$) measure static visual grounding, whereas $P_2$ MAE, $P_2$@20 ($r=20\text{ px}$), Stop MAE, and Stop@80 ($r=80\text{ px}$) serve as planning reference-agreement proxies that quantify how closely predicted contact and stopping choices match recorded play.

To evaluate whole-route geometric discrepancy when vertex counts $n$ and $m$ differ, both polylines are resampled by equal arc length into $K=64$ ordered points, $\hat{S}=(\hat{s}_1,\dots,\hat{s}_K)$ and $S=(s_1,\dots,s_K)$. We compute bidirectional Chamfer distance and order-preserving discrete Fr\'echet distance:
\begin{equation}
\begin{aligned}
\mathrm{Chamfer}(\hat{S},S) &= \frac{1}{2K}\!\sum_{a=1}^{K}\min_{b}\|\hat{s}_a-s_b\|_2 \\
&\quad + \frac{1}{2K}\!\sum_{b=1}^{K}\min_{a}\|s_b-\hat{s}_a\|_2,\\
\mathrm{Fr\acute{e}chet}(\hat{S},S) &= \min_{\pi\in\Pi_K}\;\max_{(a,b)\in\pi}\|\hat{s}_a-s_b\|_2,
\end{aligned}
\end{equation}
where $\Pi_K$ denotes the set of monotone order-preserving couplings over $\{1,\dots,K\}$. Chamfer captures spatial proximity, whereas discrete Fr\'echet penalizes sequential disorder and worst-case path excursion.

\subsection{Physics and Pass Metrics}
Low distance to a reference route does not guarantee physical validity, as a predicted path may still go out of bounds, miss the target's contact envelope, or violate rebound geometry. Our self-implemented physical-validation engine maps coordinates to a $1000\times2000$ canonical table and evaluates three decidable constraint families: (1) \textbf{table containment} $c_{\mathrm{tab}}(\hat{\tau})\in\{0,1\}$, testing whether all vertices lie within table boundaries; (2) \textbf{first-contact geometry (Contact)} $c_{\mathrm{cnt}}(\hat{\tau})\in\{0,1,\mathrm{na}\}$, testing start consistency, the target ball's contact envelope, forward approach side, and absence of earlier obstacle-ball collisions along $\hat{P}_1\to\hat{P}_2$; and (3) \textbf{declared cushion rebound (Cushion)} $c_{\mathrm{csh}}(\hat{\tau})\in\{0,1,\mathrm{na}\}$, testing rail proximity, valid incoming/outgoing normal directions, and nondegenerate segments for declared rebounds (an omitted cushion declaration is not counted as a pass). Let $V$ denote valid routes with at least one decidable check and $F\subseteq V$ denote routes failing at least one check; the stroke-level physical failure rate is
\begin{equation}
\begin{aligned}
F &= \bigl\{\hat{\tau}\in V \;\big|\; c_{\mathrm{tab}}=0 \lor c_{\mathrm{cnt}}=0 \lor c_{\mathrm{csh}}=0\bigr\},\\
\mathrm{PhysicalFail} &= 100\,\frac{|F|}{|V|}.
\end{aligned}
\end{equation}

Because a table layout may admit multiple legal object balls, comparing post-contact routes against a single recording across all strokes conflates choosing an alternative target with failing post-contact physics. To control for target choice, we gate on the \textbf{$P_2$-eligible subset} $E_m$ where the predicted first contact aligns with the recorded shot, and define two complementary conditional metrics---\textbf{Prediction Pass} ($\mathrm{PredPass}$) and \textbf{Condition Pass} ($\mathrm{Pass}_{\mathrm{cond}}$):
\begin{equation}
\begin{aligned}
E_m &= \Bigl\{i\in\{1,\dots,N\}\;\Big|\;\|\hat{P}_2^{(i)}-P_2^{(i)}\|_2\le 20\text{ px}\Bigr\},\\[2pt]
\mathrm{PredPass} &= 100\,\frac{|J_m|}{|E_m|},\qquad
\mathrm{Pass}_{\mathrm{cond}} = 100\,\frac{|A_m|}{|E_m|},\\
\mathrm{Pass}_{\mathrm{full}} &= 100\,\frac{|A_m|}{N}.
\end{aligned}
\end{equation}
Their design purposes and criteria are distinct: (1) $\mathrm{PredPass}$ isolates physical-geometry feasibility after aligning first contact, without referencing recorded stopping positions or departure directions; a stroke $i\in J_m\subseteq E_m$ must jointly pass table containment, independent first-contact and forward-incidence checks, post-contact tangent direction ($\le 90^\circ$ from the theoretical tangent), and all applicable declared cushion checks (enabled when $>3$ real points declare a rebound). (2) $\mathrm{Pass}_{\mathrm{cond}}$ additionally requires agreement with the recorded demonstration: a stroke $i\in A_m\subseteq E_m$ must satisfy start Euclidean error $\le 10\text{ px}$, stop coordinate $\mathrm{RMSE}\le 200\text{ px}$, rectified departure-direction error $\le 60^\circ$, table containment, collision-direction evidence, a reference-aware contact check, and applicable cushion/event conditions (tolerances and denominators are in the supplement).

\subsection{Engine Tolerances and Unknown States}

\begin{table}[t]\centering\footnotesize
\begin{tabular}{@{}lrrr@{}}\toprule
Model & Failed & Assessed & Fail (\%)\\\midrule
GPT-6.1 Sol & 49 & 256 & 19.1\\
Gemini 3.8 Flash & 64 & 256 & 25.0\\
DeepSeek V4.1 Flash & 164 & 256 & 64.1\\
Claude Sonnet 5.5 & 183 & 256 & 71.5\\
Qwen3.8-27B (base) & 173 & 256 & 67.6\\
Claude Opus 5.5 & 47 & 254 & 18.5\\
GPT-6 Astra & 56 & 256 & 21.9\\
Gemini 4 Argon & 36 & 256 & 14.1\\
Qwen4 Max & 52 & 256 & 20.3\\
\bottomrule\end{tabular}
\caption{Physical-failure counts. The denominator contains valid routes with at least one decidable physical check; each stroke contributes at most one failure.}
\label{tab:physical-fail-counts}
\end{table}

Our self-implemented physical-validation engine checks table containment, legal first-contact geometry, and declared cushion events. The current implementation maps coordinates to a $1000\times2000$ canonical table, using a containment margin of 15, a rail-proximity band of 75, and a normal-direction tolerance of 3 in canonical-table units. First-contact checks include start consistency, the contact envelope, approach side, and earlier obstacle intersections; cushion checks require rail proximity, consistent incoming/outgoing normal directions, and nondegenerate segments. Tangential events or ambiguous corner assignments can remain undecidable.

Physical Fail uses valid routes with at least one decidable check as its denominator and routes with any explicitly failed check as its numerator. Multiple violations in one stroke are counted once; undecidable or inapplicable checks are neither failures nor passes. Opus has 254 assessable routes and each other model has 256, within the same 256-stroke cohort. The engine validates the implemented physical constraints rather than certifying complete dynamics for unspecified speed, spin, or friction; absence of an explicit failure does not imply that every check was supported by evidence.

\subsection{Prediction Success and Coverage}

\begin{table}[ht]\centering\scriptsize
\setlength{\tabcolsep}{3pt}
\begin{tabular}{lrrrrr}\toprule
Model & Eligible & Pass & Fail & Unknown & Rate\\\midrule
GPT-6.1 Sol & 218 & 104 & 36 & 78 & 47.7\\
Gemini 3.8 Flash & 222 & 87 & 53 & 82 & 39.2\\
DeepSeek V4.1 Flash & 174 & 34 & 81 & 59 & 19.5\\
Claude Sonnet 5.5 & 122 & 23 & 69 & 30 & 18.9\\
Qwen3.8-27B & 128 & 28 & 63 & 37 & 21.9\\
Claude Opus 5.5 & 213 & 83 & 57 & 73 & 39.0\\
GPT-6 Astra & 217 & 105 & 35 & 77 & 48.4\\
Gemini 4 Argon & 214 & 97 & 49 & 68 & 45.3\\
Qwen4 Max & 211 & 69 & 67 & 75 & 32.7\\
CoT SFT (initial) & 170 & 41 & 82 & 47 & 24.1\\
CoT SFT (reported repeat) & 173 & 41 & 81 & 51 & 23.7\\
\bottomrule\end{tabular}
\caption{Prediction Pass accounting. Eligible denotes $P_2$ error at most 20 pixels; Rate is Pass/Eligible in percent, retaining unknown cases in the denominator.}
\label{tab:prediction-counts}
\end{table}

Prediction Pass is computed per stroke within $P_2$ Euclidean error at most 20 pixels. Predictions must be valid, lie inside the table, and pass independent first-contact geometry and forward-incidence checks, with post-contact deviation from the theoretical tangent at most $90^\circ$. A negative contact-detector result unsupported by the reference self-check becomes unknown rather than being replaced by reference-contact proximity as an independent pass. After trailing padding is removed, cushion checks apply only when there are more than three real points and a declared cushion, and all declared cushions must pass. Inapplicable cushions do not count as individual cushion successes; missing evidence is not a joint pass.

The joint-geometry rate excludes reference stopping and departure-similarity thresholds and differs from Condition Pass, which permits a reference-evidence fallback; neither is the complement of Physical Fail. Models can have different $P_2$-eligible sets, so we report numerators, denominators, unknown counts, and cohort coverage, and supplement the supervision comparison with shared-$P_2$-eligible samples.

\subsection{Reference-Conditioned Screening}

\begin{table*}[t]\centering\small
\setlength{\tabcolsep}{5pt}
\begin{tabular}{lrrrrr}\toprule
Model & Distance coverage & $P_2$ eligible & Auto pass & Conditional (\%) & Full cohort (\%) \\
\midrule
GPT-6.1 Sol & 256/256 & 218/256 & 73 & 33.5 & 28.5 \\
Gemini 4 Argon & 256/256 & 214/256 & 65 & 30.4 & 25.4 \\
Claude Opus 5.5 & 254/256 & 213/256 & 64 & 30.0 & 25.0 \\
GPT-6 Astra & 256/256 & 217/256 & 64 & 29.5 & 25.0 \\
Gemini 3.8 Flash & 256/256 & 222/256 & 58 & 26.1 & 22.7 \\
Qwen4 Max & 256/256 & 211/256 & 44 & 20.9 & 17.2 \\
DeepSeek V4.1 Flash & 256/256 & 174/256 & 29 & 16.7 & 11.3 \\
Qwen3.8-27B (base) & 256/256 & 128/256 & 15 & 11.7 & 5.9 \\
Claude Sonnet 5.5 & 256/256 & 122/256 & 10 & 8.2 & 3.9 \\
\bottomrule\end{tabular}
\caption{Automatic acceptance in the 15 November 2026 snapshot, ranked by full-cohort rate. Conditional rates divide automatic passes by model-specific $P_2$-eligible counts; full-cohort rates divide by all 256 inputs. Continuous distances average over valid subsets. All nine models use the same automatic rule without model-specific human exclusions.}
\label{tab:acceptance-accounting}
\end{table*}

The frozen screen uses $\|\hat P_1-P_1\|_2\leq10$ and $\|\hat P_2-P_2\|_2\leq20$ in original-image pixels. Stopping RMSE is $\|\hat P_n-P_n\|_2/\sqrt{2}\leq200$, distinct from the main table's coordinate MAE. Departure error is the absolute angle between predicted and reference $P_2\!\rightarrow\!P_3$ after table rectification, bounded by $60^\circ$. Collision-direction evidence must be available, indicate forward incidence toward the recorded target, and have tangent deviation at most $90^\circ$. Missing or reversed direction evidence requires review; the angle gate does not prove impossibility for every spin state.

The route must remain inside the table. Declared cushion events must pass the cushion check. An intermediate turn or secondary ball-contact event must match the reference event type at the same index within 40 original-image pixels; otherwise it requires review. A failed first-contact geometry check rejects the prediction when the same check accepts the recorded reference. If the reference check itself lacks support, reference proximity can anchor contact with a warning rather than treating the detection inventory as decisive. Therefore, Pass is a reference-supported screen and need not be a strict subset of the separate Contact column's passes.

The reported automatic counts apply the same frozen rules without model-specific review exclusions. Earlier manually filtered counts are not mixed with these numerators. Table~\ref{tab:acceptance-accounting} reports distance coverage, $P_2$-eligible counts, automatic passes, and both rates; Table~\ref{tab:geometry-counts} gives passed/assessable counts for contact and cushion checks. These automatic statistics are not fully human-verified accuracy estimates.

The current 200-pixel/$60^\circ$ thresholds retain an earlier frozen policy. The calibration record archived on 12 November searched stopping RMSE thresholds $\{80,120,160,200\}$ and departure thresholds $\{20,40,60\}^\circ$, requiring at least five automatic passes and calibration precision at least 0.85, then maximizing recall. In that historical record, 51 eligible human labels from five calibration frames yielded 19 true and three false automatic passes; twelve designated validation frames had no eligible human labels. These historical records do not validate the newly added models. Current full-cohort acceptance should therefore be read as coverage under a frozen screen, not held-out human accuracy.

The frozen Condition screen has no whole-route Fr\'echet or Chamfer threshold and does not require every reference event to be reproduced. It checks declared events and conditions on the start, contact, departure, and stop. A short route can therefore pass while omitting later recorded behavior; pass rates must be read alongside route distances, event coverage, and qualitative cases.

\section{Expert-Guided Rationale Construction}\label{supp:cot}

\begin{figure*}[t]
\centering
\begin{tcolorbox}[enhanced,width=0.98\textwidth,colback=black!2,colframe=supppurple,
 colbacktitle=supppurple,coltitle=white,fonttitle=\large\bfseries,
 title={Teacher Prompt for Evidence-Grounded Snooker Coaching},
 boxrule=0pt,arc=4mm,left=3mm,right=3mm,top=2mm,bottom=2mm,toptitle=1.5mm,bottomtitle=1.5mm]
\small
\textbf{Task.} Inspect \texttt{\{pre-shot image\}} and the teacher-only \texttt{\{shot evidence\}}. Write concise first-person coaching notes for the recorded shot, normally 300--750 English words and no more than 1,000. Use only the image and supported evidence; do not invent competing pots or guaranteed outcomes.
\begin{itemize}\setlength{\itemsep}{2pt}\setlength{\parsep}{0pt}\setlength{\topsep}{3pt}
\item \textbf{Read the layout.} Locate the visible cue ball and relevant object balls. Estimate \texttt{cue\_start} independently in full-image 0--1000 coordinates; describe the selected ball in \texttt{layout}.
\item \textbf{Explain the current pot.} In \texttt{current\_shot}, name the selected ball, supported pocket, contact side, and incoming approach. Work from the object-ball potting line to cue-ball contact geometry. Do not name a pocket if its line is unknown.
\item \textbf{Trace positional play.} In \texttt{cue\_route}, explain the initial departure, every supported cushion or secondary contact in order, and the stopping region using visible landmarks. Do not copy reference cue-ball coordinates, point IDs, or unsupported spin, power, and exact angles.
\item \textbf{Plan the next two shots.} In \texttt{next\_shot}, identify the color to position for after a red, or identify the next red by its current-image center after a color. In \texttt{third\_shot}, explain the following target and angle when supported; otherwise use \texttt{null}. Preserve each coordinate's image-frame scope.
\item \textbf{Audit separately.} Use \texttt{teacher\_audit} with status \texttt{supported}, \texttt{uncertain}, or \texttt{conflict} and an issues list. Do not rationalize contradictions or mention private reference evidence inside the coaching notes.
\item \textbf{Return one JSON object only:} \texttt{cue\_start}, \texttt{layout}, \texttt{current\_shot}, \texttt{cue\_route}, \texttt{next\_shot}, \texttt{third\_shot}, \texttt{teacher\_audit}. No answer tags, Markdown fences, or student route answer. Each description is a single paragraph.
\end{itemize}
\textbf{Teacher-only evidence:} \texttt{\{reference route; supported object-ball potting line; next two targets; coordinate scopes; uncertainty flags\}}.\par\smallskip
\textbf{Student assembly:} use the original image/task prompt, the retained coaching explanation, and the unchanged reference trajectory as its final answer. Audit fields and future evidence are not student inputs.
\end{tcolorbox}
\caption{Editable teacher-prompt template, condensed from the actual schema. Private labels support explanation construction, not student inference. The teacher emits a structured rationale; the final trajectory is assembled separately. Suppressing explicit reference wording does not establish independent or causally faithful reasoning.}
\label{fig:teacher-rationale-prompt}
\end{figure*}

\paragraph{Training subset.} The reported SFT-CoT checkpoint uses 3,283 retained rationale-bearing examples, rather than all 6,398 training trajectories. The filtering counts below describe this training subset.

Snooker-expert guidance shaped and refined the teacher prompt: work backward from the potting line to first-contact geometry, relate post-contact cue-ball motion to positional play, and explain the next two shots. During red--color alternation, explanations identify the color to position for after a red and the next red by its center in the current image after a color. Gemini 4 Argon generates explanations from the original pre-strike image, reference route, and available current-shot and continuation evidence. Continuation associations retain their coordinate-frame scope, and the teacher is instructed not to assert unsupported spin, exact angles, or guaranteed pots.

Teacher-explanation generation is separated from student-answer assembly. Structured teacher outputs cover layout, the current pot, the cue-ball route, and the next two shots, with a separate audit field for uncertainty or conflict. Automated checks cover output structure, ball colors, pockets, ball centers, event order, and explicit copying of reference cue-ball coordinates; geometry checks additionally screen conflicts between first contact and the potting line. Development reviewed two-shot and then eight-shot pilots; bulk processing also recorded image-based spot checks of 12 and 18 examples covering direct, one-cushion, and multi-cushion routes. The final CoT data are reviewed by three human experts.

Targeted repair retained 1,669 existing candidates and recovered 1,614 of 1,747 held examples, yielding 3,283 final rationale--trajectory pairs (51.3\% of the 6,398 unique training strokes), not 3,283 additional strokes. The remaining 3,115 strokes have trajectory labels without retained rationales. Of the held candidates, 133 were excluded: 121 still required verification of first-contact geometry or event order, and 12 teacher explanations failed checks after retries. Cases with localized events but missing intermediate observations retain missingness flags without fabricated route points. Final examples reuse images and unchanged reference trajectories from the 6,398-stroke training set, with no image overlap with the 256 evaluation strokes. The rationales are conditioned on reference answers and continuation evidence; suppressing explicit reference wording does not establish independent or causally faithful reasoning.

The main paper's coaching example illustrates why endpoint-only supervision is incomplete. Without an easy direct red-ball continuation, one route develops a red toward a pocket, another preserves a direct position but leaves a longer next shot, and a third develops the cluster before linking to the red above and right of the black. An explanation should distinguish intention, visible geometry, and outcomes dependent on execution parameters rather than declare every candidate guaranteed to succeed.

\subsection{Teacher--Student Information Boundary}
The teacher can access reference routes, supported potting lines, and evidence from the next two shots to construct training explanations; student inference receives neither those labels nor audit fields. Explanation quality is also distinct from physical realizability: review by three experts can reduce unsupported statements without measuring every force and spin parameter. We treat these explanations as supervision, not independent ground truth for causal reasoning.

\section{Additional Benchmark Analyses}\label{supp:analysis}
All models share the 256 strokes, references, and scoring rules. Continuous distances use valid results: 254 for Opus and 256 for the other configurations in the nine-model comparison. Qwen4 Max receives an additional coordinate explanation with image dimensions, the normalization formula, and a synthetic center-point example; shared data and scoring do not imply identical wording in every prompt.

\begin{table}[t]\centering\small
\setlength{\tabcolsep}{5pt}
\begin{tabular}{lrr}\toprule
Model & Inside table $\uparrow$ & Tangent reversal $\downarrow$ \\
\midrule
GPT-6.1 Sol & 100.0 (256/256) & 21.9 (40/183) \\
Gemini 4 Argon & 100.0 (256/256) & 24.5 (45/184) \\
Claude Opus 5.5 & 99.2 (254/256) & 34.1 (61/179) \\
GPT-6 Astra & 100.0 (256/256) & 19.7 (35/178) \\
Gemini 3.8 Flash & 97.3 (249/256) & 22.4 (39/174) \\
Qwen4 Max & 100.0 (256/256) & 42.7 (76/178) \\
DeepSeek V4.1 Flash & 94.5 (242/256) & 35.0 (64/183) \\
Qwen3.8-27B (base) & 94.9 (243/256) & 31.0 (58/187) \\
Claude Sonnet 5.5 & 91.4 (234/256) & 32.3 (61/189) \\
\bottomrule\end{tabular}
\caption{Additional diagnostics on the same 256-stroke cohort. Values are percentages (passed/judged or reversal/measurable).}
\label{tab:trajectory-extra}
\end{table}

\begin{table}[t]\centering\small
\setlength{\tabcolsep}{5pt}
\begin{tabular}{lrr}\toprule
Model & Contact & Cushion \\
\midrule
GPT-6.1 Sol & 81.0 (200/247) & 90.5 (38/42) \\
Gemini 4 Argon & 89.9 (222/247) & 81.5 (66/81) \\
Claude Opus 5.5 & 80.6 (199/247) & 93.3 (28/30) \\
GPT-6 Astra & 78.9 (195/247) & 80.0 (32/40) \\
Gemini 3.8 Flash & 76.1 (188/247) & 98.8 (82/83) \\
Qwen4 Max & 79.4 (196/247) & 83.9 (26/31) \\
DeepSeek V4.1 Flash & 35.6 (88/247) & 78.6 (44/56) \\
Qwen3.8-27B (base) & 34.4 (85/247) & 67.9 (38/56) \\
Claude Sonnet 5.5 & 29.1 (72/247) & 53.7 (36/67) \\
\bottomrule\end{tabular}
\caption{Denominators for the main-table physical constraints. Values are percentages (passed/assessable). Cushion checks assess only declared events.}
\label{tab:geometry-counts}
\end{table}

The tangent-reversal diagnostic uses 204 available recorded target/pocket lines, excluding near-normal incidence within $3^\circ$ and degenerate departures. It compares the post-contact direction with the incoming direction after removing the component along the target line, counting deviations above $90^\circ$ as reversals. It is conditional on the recorded target choice and does not certify full dynamics.

\subsection{Reference-Cushion Strata}
\begin{table*}[t]\centering\footnotesize
\caption{Stratification accounting. Each stratum gives valid responses / $P_2$-eligible responses / joint physical passes. Omission counts report fewer declared cushions than recorded among valid reference-cushion routes (not a replacement for the frozen Prediction Pass). Invalid outputs never count as passes.}
\label{tab:complexity-counts}
\setlength{\tabcolsep}{5pt}
\begin{tabular}{lrrrrr}\toprule
Model & 0 cushions & 1 cushion & $\geq2$ cushions & Omitted: 1 & Omitted: $\geq2$ \\
\midrule
Gemini 4 Argon & 142 / 115 / 53 & 90 / 82 / 35 & 24 / 17 / 9 & 46/90 & 23/24 \\
Claude Opus 5.5 & 141 / 112 / 44 & 89 / 84 / 34 & 24 / 17 / 5 & 70/89 & 24/24 \\
GPT-6 Astra & 142 / 120 / 56 & 90 / 79 / 41 & 24 / 18 / 8 & 66/90 & 24/24 \\
Qwen4 Max & 142 / 116 / 35 & 90 / 76 / 28 & 24 / 19 / 6 & 75/90 & 24/24 \\
GPT-6.1 Sol & 142 / 114 / 54 & 90 / 85 / 40 & 24 / 19 / 10 & 68/90 & 24/24 \\
Gemini 3.8 Flash & 142 / 121 / 43 & 90 / 82 / 36 & 24 / 19 / 8 & 49/90 & 23/24 \\
DeepSeek V4.1 Flash & 142 / 91 / 18 & 90 / 67 / 14 & 24 / 16 / 2 & 64/90 & 24/24 \\
Claude Sonnet 5.5 & 142 / 61 / 13 & 90 / 48 / 9 & 24 / 13 / 1 & 71/90 & 24/24 \\
Qwen3.8-27B (base) & 142 / 68 / 15 & 90 / 47 / 8 & 24 / 13 / 5 & 73/90 & 23/24 \\
27B-expert & 142 / 87 / 23 & 89 / 70 / 15 & 24 / 16 / 3 & 60/89 & 24/24 \\
Human (3 experts) & 142 / 120 / 50 & 90 / 79 / 31 & 24 / 22 / 9 & 22/90 & 19/24 \\
\bottomrule\end{tabular}\end{table*}

\begin{table*}[t]\centering\footnotesize
\caption{Stage-level necessary-geometry diagnostics within the same model-specific $P_2$-eligible strata. Contact is the joint first-contact/forward-incidence/tangent-side check (passed/eligible); rebound is the declared cushion check (passed/applicable). No applicable rebound is shown as --, not success. These checks do not assess an omitted event or full spin-dependent dynamics.}
\label{tab:complexity-stages}
\setlength{\tabcolsep}{5pt}
\begin{tabular}{lrrrrrr}\toprule
 & \multicolumn{2}{c}{0 cushions} & \multicolumn{2}{c}{1 cushion} & \multicolumn{2}{c}{$\geq2$ cushions} \\
\cmidrule(lr){2-3}\cmidrule(lr){4-5}\cmidrule(lr){6-7}
Model & Contact & Rebound & Contact & Rebound & Contact & Rebound \\
\midrule
Gemini 4 Argon & 54/115 & 14/16 & 39/82 & 36/44 & 9/17 & 8/9 \\
Claude Opus 5.5 & 44/112 & 1/1 & 34/84 & 15/17 & 5/17 & 1/1 \\
GPT-6 Astra & 57/120 & 1/2 & 42/79 & 17/21 & 8/18 & 3/4 \\
Qwen4 Max & 35/116 & 4/4 & 29/76 & 10/13 & 6/19 & 4/5 \\
GPT-6.1 Sol & 55/114 & 4/5 & 41/85 & 18/20 & 10/19 & 5/5 \\
Gemini 3.8 Flash & 44/121 & 26/27 & 38/82 & 37/37 & 8/19 & 10/10 \\
DeepSeek V4.1 Flash & 18/91 & 7/10 & 16/67 & 14/19 & 2/16 & 4/4 \\
Claude Sonnet 5.5 & 13/61 & 6/14 & 9/48 & 7/8 & 1/13 & 2/2 \\
Qwen3.8-27B (base) & 19/68 & 12/18 & 10/47 & 9/13 & 5/13 & 1/1 \\
27B-expert & 26/87 & 18/24 & 16/70 & 19/23 & 3/16 & 4/5 \\
Human (3 experts) & 57/120 & 16/25 & 32/79 & 56/59 & 10/22 & 14/15 \\
\bottomrule\end{tabular}\end{table*}

Reference routes define 142 no-cushion, 90 one-cushion, and 24 multi-cushion strokes before inspecting model outputs. No cushion does not mean no secondary ball contact, and these are observational strata rather than controlled experiments. Alongside conditional physical passes, we report routes declaring fewer cushions than the reference to expose event omissions hidden by short predictions. With only 24 multi-cushion strokes, we do not fit a general complexity law.

\subsection{Expert Route Evaluation}
Three semi-professional experts independently annotate the 256 images before their routes are aggregated to one per image. The interface shows the unmarked pre-strike image and the same legally-on-color rule, without reference or model routes. Aggregated routes comprise 137 three-point, 99 four-point, and 20 five-point predictions. Individual ability or inter-rater variance cannot be inferred from this aggregate, and prior image exposure was not measured.

The audit flags six possible object-center clicks at $P_2$, five possible alternative legal reds, fifteen declared-cushion conflicts, and 44 contact conflicts whose reference self-check also fails. These overlapping flags are not confirmed error totals. A nine-case purposive review confirms two object-center clicks and two secondary-contact/cushion-type confusions; it cannot estimate random-sample accuracy.

\subsection{Small-Scale Planning Development}
\begin{table*}[t]\centering\small
\setlength{\tabcolsep}{6pt}
\begin{tabular}{llrrrrrrr}\toprule
Setting & Protocol & Valid & $P_1$ MAE & $P_2$ MAE & Stop MAE & Chamfer & Fr\'echet & Contact pass \\
\midrule
Route & Route & 16/16 & 1.84 & 48.80 & 145.12 & 61.35 & 251.68 & 9/16 \\
P1 & Plan & 15/16 & 2.11 & 37.47 & 100.06 & 35.37 & 183.17 & 10/16 \\
P2 & Plan & 16/16 & 27.30 & 90.92 & 167.83 & 97.45 & 316.41 & 3/16 \\
P3 & Plan & 16/16 & 2.34 & 46.31 & 143.76 & 52.74 & 236.67 & 7/16 \\
P4 & Plan & 16/16 & 1.97 & 28.91 & 113.45 & 40.90 & 182.65 & 8/16 \\
P5 & Plan & 16/16 & 3.79 & 57.92 & 134.10 & 60.27 & 228.87 & 8/16 \\
P6 & Plan & 16/16 & 1.97 & 42.92 & 161.08 & 64.20 & 267.52 & 3/16 \\
P7 & Plan & 16/16 & 2.17 & 33.57 & 108.92 & 39.75 & 189.79 & 7/16 \\
P8 & Plan & 14/16 & 22.05 & 45.35 & 144.85 & 60.92 & 249.02 & 8/16 \\
P9 & Plan & 13/16 & 9.89 & 25.30 & 122.49 & 46.94 & 204.13 & 10/16 \\
\bottomrule\end{tabular}
\caption{All saved Qwen3.8-27B settings on the same 16-stroke planning-development cohort. Route uses route-only output; P1--P9 declare current and next targets. Distances are conditional means in pixels against the recorded route, not scores of alternative-plan quality. Contact checks additionally enforce the declared target for the Plan protocol.}
\label{tab:planning-dev}
\end{table*}

A separate 16-stroke study compares ten saved prompt configurations within one scoring visit: twelve no-cushion, three one-cushion, and one multi-cushion route. Models declare current and next targets in addition to a route, with coverage between 13/16 and 16/16. Repeated development access and changing target/answer contracts make this an interface and failure-mechanism diagnostic, not an independent planning leaderboard or a causal comparison of prompting methods.

\section{Supervised Adaptation and Matched Diagnostics}
\label{sec:expert-supp}
The two 27B adapters are independently initialized from the same base and trained for two epochs. Point SFT uses 6,398 examples and expert uses a 3,283-example subset, not additional data. Training minimizes supervised token cross-entropy without an RL reward.

\begin{table}[htbp]\centering\small
\caption{Training configuration. Time spans first-to-last TensorBoard loss records, including intervening checkpoint overhead but excluding earlier initialization and saving after the last record.}
\begin{tabular}{@{}lrr@{}}\toprule
 & Point SFT & Expert \\\midrule
Training examples & 6,398 & 3,283\\
Epochs / updates & 2 / 398 & 2 / 204\\
LoRA rank / scaling & 16 / 32 & 16 / 32\\
Global / per-device batch & 32 / 1 & 32 / 1\\
Devices / precision & 8 / BF16 & 8 / BF16\\
Peak learning rate & $2\times10^{-5}$ & $2\times10^{-5}$\\
Warmup / schedule & 5\% / cosine & 5\% / cosine\\
Training time (min) & 110.0 & 62.5\\
First / last token loss & 0.945 / 0.476 & 1.298 / 0.615\\
\bottomrule\end{tabular}
\end{table}

Point SFT supervises answers without rationales; expert supervises rationales and final answers, including current/next targets and event-typed routes. Both use AdamW ($\beta_1=0.9,\beta_2=0.999$, zero weight decay, gradient clipping at 1), training sequence length 4,096, and language-layer LoRA with frozen original weights and vision modules. Different supervised tokens make absolute losses unsuitable for comparing physical understanding across models.

The main comparison uses base, concise-thinking point SFT, and expert with total generation budgets of 32,768, 4,096, and 16,384 tokens. Point SFT's requested 800-token reasoning target is soft; the hard limit includes thinking and the final answer. All 39 unfinished point-SFT outputs hit the generation limit; all 217 completed answers contain nonempty, closed thinking. Failures remain in the 256-input denominator, whereas distance means use completed outputs.

\begin{table}[htbp]\centering\footnotesize
\caption{Inference settings of the same point-SFT weights. One generation per input; no per-case best-of selection. Conditional rates use each row's eligible subset.}
\begin{tabular}{@{}lrrrr@{}}\toprule
 & Final & $P_2$ eligible & Prediction & Condition\\\midrule
Thinking off & 256 & 196 & 83/196 & 54/196\\
Concise thinking & 217 & 145 & 40/145 & 26/145\\
\bottomrule\end{tabular}
\end{table}
The no-thinking retest achieves $P_2$ MAE 30.36 pixels, Stop MAE 157.30, and Fr\'echet 285.39. It is a new inference run and is not pooled by best score with the historical 59/256 passes. On the same 217 strokes completed by the thinking model, no-thinking and thinking pass Condition on 47 and 26 strokes, respectively; truncation alone does not explain the difference. Prompt and budget also change, so this is not an isolated ablation of the thinking mechanism.

\begin{table}[htbp]\centering\footnotesize
\caption{Original point-count frequencies. 0 denotes no final route, not a zero-point trajectory. Rare long routes are retained.}
\begin{tabular}{@{}lrrrrrrr@{}}\toprule
 & 3 & 4 & 5 & 6 & 7 & 8 & 0\\\midrule
Train & 3547 & 2307 & 488 & 53 & 2 & 1 & 0\\
Test & 133 & 94 & 24 & 4 & 1 & 0 & 0\\
Point SFT (on) & 176 & 41 & 0 & 0 & 0 & 0 & 39\\
Expert (on) & 176 & 77 & 1 & 1 & 0 & 0 & 1\\
Point SFT (off) & 181 & 69 & 6 & 0 & 0 & 0 & 0\\
\bottomrule\end{tabular}
\end{table}
Distribution curves use original frequencies at integer counts, joined by shape-preserving piecewise cubic interpolation. They are not kernel-density estimates, and area under a curve has no probability interpretation. Each denominator is the training count or all 256 evaluation inputs, without renormalizing over completed outputs.

To separate denominator changes, we also compare common contact-eligible subsets. Base and expert share 105 strokes: Prediction passes are 22 and 30, and Condition passes 13 and 21. Thinking point SFT and expert share 121 strokes: Prediction passes are 37 and 29, and Condition passes 24 and 21. Thus, expert's contact-coverage gain does not automatically translate into conditional physical gains under these configurations; it does not establish an independent causal effect of CoT supervision.
\subsection{Repeated Inference with the Same Weights}

The reported CoT model is trained on the 3,283 rationale--trajectory pairs described above and evaluated at checkpoint 204. Both base and SFT-CoT configurations enable medium-effort thinking; the base uses a normal generation cap of 32,768 tokens, versus 16,384 for CoT. Their prompts and answer contracts also differ, preventing an interpretation of configuration differences as an isolated causal effect of CoT supervision.

The main tables and analysis consistently report the second inference run with the same weights: 255/256 valid routes, 173 contact-eligible responses, 41 Prediction Passes (23.7\%), and 31 Condition Passes (17.9\%). This run was selected for its higher Condition Pass; the initial run yielded 254 valid routes, 170 eligible responses, 41 Prediction Passes (24.1\%), and 23 Condition Passes (13.5\%). Both runs use the same weights, prompt, and thinking configuration. The repeat is not an independent training seed, and reported metrics are not assembled from per-metric best values across runs.

\clearpage
\twocolumn[{%
\begin{minipage}{\textwidth}
\captionsetup{hypcap=false}
\subsection{A Successful Single-Cushion Comparison}
\label{sec:supp-cushion-success}
To complement the local three-point improvements of our RL model below, we show a four-point prediction from a flagship model. This example requires a bottom-cushion encounter and a return segment after first contact, beyond locating the target ball. We inspect the full event sequence, motion directions, and stop. This is a post-hoc qualitative example, not a new success-rate estimate.
\begin{center}
\includegraphics[width=.96\textwidth]{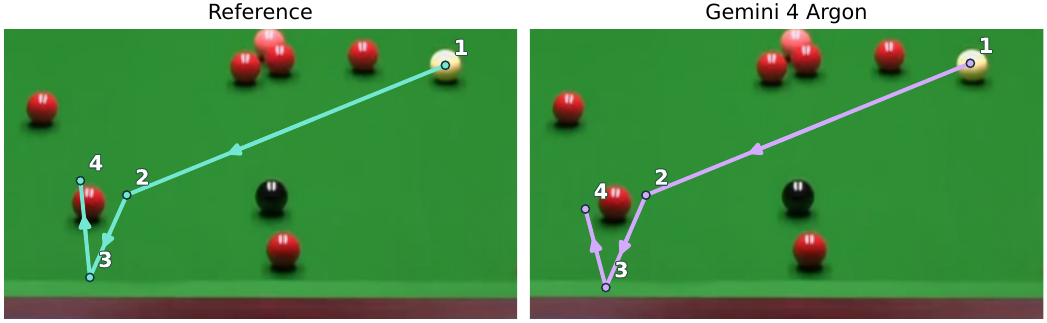}
\end{center}
\captionof{figure}{Reference agreement on a single-cushion stroke. Left: recorded reference; right: the original Gemini 4 Argon prediction, using the same source image and crop. Numbers indicate start, first contact, cushion, and stop; arrows follow motion order. The model preserves travel toward the bottom cushion followed by a return, but its stop remains left and below the reference rather than exactly reconstructed.}
\label{fig:supp-cushion-success}
\end{minipage}
\vspace{8pt}
}]

\paragraph{What succeeds.} In this Stuart Bingham stroke, the model predicts first contact and retains both the bottom-cushion encounter and the subsequent return. First-contact error is 6.5 pixels; initial post-contact departure differs from the reference by $0.4^\circ$ in rectified-table coordinates, and stopping-coordinate RMSE is 23.4 pixels. Every predicted point is retained in the figure; neither the rebound nor the stop is repositioned for presentation.

\paragraph{Scope of the success.} Prediction and reference share start, first contact, one cushion event, and stop. Both contact and cushion conditions pass the frozen geometric checks; the reference has neither provenance flags nor a contact-fallback warning. Rebound location and return distance nevertheless retain residual errors. These observations support close reference agreement and necessary-condition satisfaction, not verification of unobserved speed, spin, or optimal tactical value.

\newpage
\begin{modeloutputbox}{Gemini 4 Argon --- model answer}
{\ttfamily\footnotesize\raggedright
\{"points": [[589.5,628.8],\\
\hspace*{8pt}[431.5,743.0], [412.0,823.0],\\
\hspace*{8pt}[402.0,755.0]],\\
"point\_types": ["start",\\
\hspace*{8pt}"first\_contact","cushion","stop"]\}\par}
\end{modeloutputbox}
The same response directly returns the route and event labels, without a textual explanation.

\paragraph{Relation to our models.} This rebound example belongs to the flagship model, not to our expert or RL model. The following section separately presents verified local RL improvements and failures. Fluent explanations, small contact errors, or nearby stops are each insufficient on their own to establish a correct complex route.

\clearpage
\twocolumn[{%
\begin{minipage}{\textwidth}
\captionsetup{hypcap=false}
\subsection{Further Successful Predictions and Model Outputs}
\label{sec:supp-more-success}
Two further strokes illustrate a short return after near-straight contact and a short downward-left departure after a cut. Both are three-point, no-cushion routes, not multi-rebound successes. Coordinates are unchanged; each box shows the actual response from the same generation as its plotted prediction.
\begin{center}
\includegraphics[width=.94\textwidth]{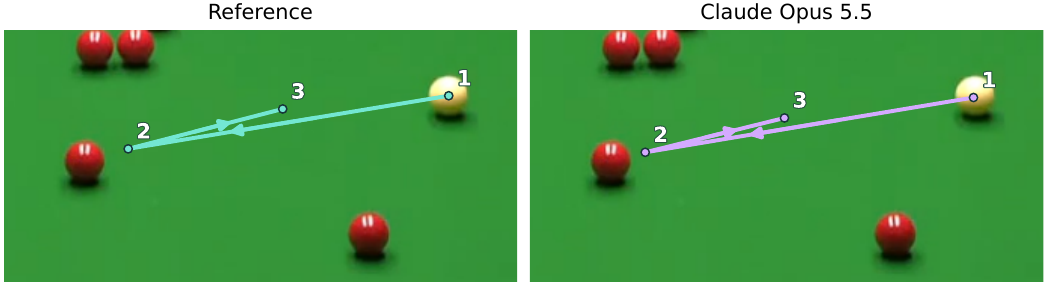}
\end{center}
\captionof{figure}{Michael Holt stroke: reference and Claude Opus 5.5 prediction. The short post-contact return is reproduced, with 7.1-pixel contact error, $1.2^\circ$ rectified-table departure error, and 13.4-pixel stopping-coordinate RMSE. Points 1, 2, and 3 denote start, first contact, and stop.}
\label{fig:supp-opus-success}
\vspace{5pt}
\begin{center}
\includegraphics[width=.94\textwidth]{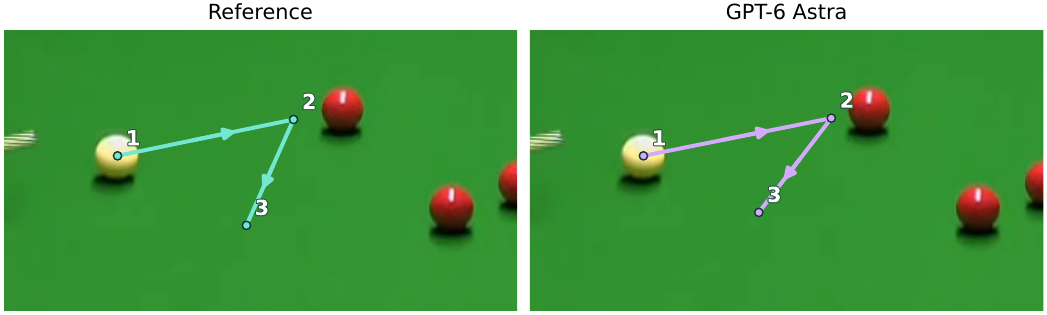}
\end{center}
\captionof{figure}{Stan Moody stroke: reference and GPT-6 Astra prediction. The model preserves the downward-left departure and short stopping distance. Contact error is 7.4 pixels, departure error $6.9^\circ$, and stopping-coordinate RMSE 8.5 pixels. Cropping and scaling are identical within each pair.}
\label{fig:supp-astra-success}
\end{minipage}
\vspace{8pt}
}]

\begin{observedcasebox}{Claude Opus 5.5 --- response excerpts}
\textbf{Select:} ``I chose a near-straight pot on the red at about (913, 780) in image pixels into the bottom-left pocket.''\\[4pt]
\textbf{Return:} ``A touch of screw brings the cue ball back slightly towards the centre-bottom area.''
\end{observedcasebox}
These sentences come from the same Opus response as Fig.~\ref{fig:supp-opus-success}; other sentences are omitted. Screw is the model's proposed mechanism, not a measured spin annotation. Coordinate agreement alone does not verify that mechanism.

\newpage
\begin{modeloutputbox}{GPT-6 Astra --- model answer}
{\ttfamily\footnotesize\raggedright
\{"points": [[357.6,624.1],\\
\hspace*{8pt}[419.8,601.9], [395.8,657.4]],\\
"point\_types": ["start",\\
\hspace*{8pt}"first\_contact","stop"]\}\par}
\end{modeloutputbox}
Astra directly returns a three-point route without a textual explanation. Both new cases pass the frozen contact check, with event-supported references and no provenance flags. They illustrate successful local route prediction without estimating overall success or establishing an optimal next shot.
\clearpage

\clearpage
\subsection{Grounded Planning in Expert Outputs}
\label{sec:supp-expert-thinking}
Our expert model can decompose aspects of shot planning into image-grounded contact geometry and continuation choices. We show short, verbatim excerpts from two evaluation responses alongside predictions from those same generations. Purple routes mark start, first contact, and stop; cyan circles identify the proposed next target. Quoted coordinates are normalized to 0--1000 over the full image. These examples examine interpretable local planning, rather than equating coherent language with correct full dynamics.

\begin{center}
\includegraphics[width=.96\columnwidth]{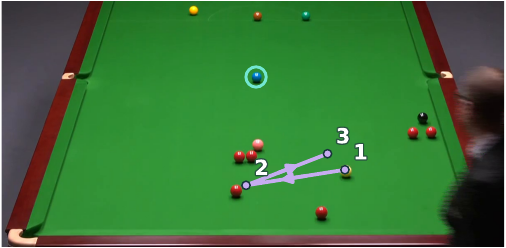}
\captionof{figure}{Red-to-blue planning. The plotted route is the expert's own prediction; its post-contact stop does not exactly match the reference.}
\label{fig:supp-expert-red-thinking}
\end{center}

\begin{observedcasebox}{Qwen3.8-27B-expert --- red-to-blue excerpts}
\textbf{Contact geometry.} ``Working backward from the pot line---which runs from (475, 724) down and left toward (206, 815)---the cue ball needs to make contact on the upper-right side of this red.''

\textbf{Continuation.} ``For the next shot, the target is the blue ball at (502, 470). Stopping the cue ball in that open region around (590, 640) leaves a clean, workable angle looking up and to the left at the blue, with an unobstructed path to the contact side of the blue and a clear view of the pot line toward the top-left corner pocket.''
\end{observedcasebox}

The response links the target pocket to the contact side and selects a legal subsequent colour. This agrees with its final coordinates: contact error is 6.7 pixels and departure error is $11.4^\circ$. Stopping-coordinate RMSE nevertheless remains 66.0 pixels; the blue is the model's proposed continuation, not a reproduction of the recorded next shot. Locally plausible planning thus coexists with inaccurate stopping control.

\newpage
\begin{center}
\includegraphics[width=.96\columnwidth]{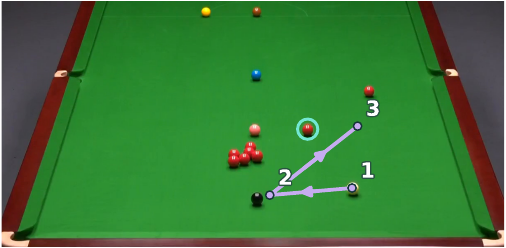}
\captionof{figure}{Black-to-red planning. The actual three-point model output is retained; the cyan circle marks its suggested subsequent red.}
\label{fig:supp-expert-black-thinking}
\end{center}

\begin{observedcasebox}{Qwen3.8-27B-expert --- black-to-red excerpts}
\textbf{Rule conditioning.} ``Since the black is the ball on, I need to pot the black and plan position for a red next.''

\textbf{Contact geometry.} ``The pot line runs from the black at (503, 741) toward the bottom-left corner pocket at (198, 825). That means the cue ball needs to strike the black on its upper-right side, opposite the pocket direction.''

\textbf{Continuation.} ``For the next shot, I want to play the red at [567, 587] into the left middle pocket.''
\end{observedcasebox}

The response uses the ball-on information supplied in the prompt, derives the contact side, and selects a visible red for continuation. Its verbal choices agree with the target fields in the final output, whose proposed stop lies to the red's right. We use this example only as a grounded planning explanation: its recorded reference has unresolved observation gaps and fails reference-contact validation, precluding certification of full-route success or optimal positioning.

Both sets of excerpts come from the reported expert evaluation run, not from training-time teacher rationales or text authored for the figures. We check ball identities, rule order, and agreement with final coordinates against the full responses before selecting short passages; erroneous reasoning is not rewritten into a correct explanation. These qualitative examples neither estimate the prevalence of good reasoning nor establish that verbal reasoning causally improves prediction.
\clearpage

\section{Exploratory Reinforcement Learning}\label{supp:rl}
Beyond supervised adaptation, we tested several 27B reinforcement-learning configurations to analyze further uses of trajectory supervision, not to introduce a new RL algorithm. This section retains completed checkpoint evaluations, including improvements and regressions. These exploratory runs differ in reward, initialization, output contract, and training duration; they are neither single-variable ablations nor multi-seed statistical estimates.

\textbf{Main observation.} RL provides measurable gains over SFT without resolving event-structure learning. Relative to its expert-SFT initialization, motion/count RL reduces mean $P_2$, stopping, and Fr\'echet errors by 13.8\%, 19.5\%, and 17.1\%, respectively, while producing minimal three-point routes throughout the test set. We separate these gains from reward shortcuts and case-level reasoning below.

\begin{table*}[t]\centering\small
\caption{Exploratory 27B post-training results on the same 256 strokes. Distances average valid outputs. Condition reports passed/$P_2$-eligible and percentage; Full uses all 256 inputs. The historical point-SFT run with thinking off is a diagnostic, not the main paper's thinking-enabled comparison.}
\label{tab:supp-rl-results}
\setlength{\tabcolsep}{4pt}
\begin{tabular}{@{}lrrrrrrr@{}}\toprule
Configuration & Step & Valid & $P_2$ MAE$\downarrow$ & Stop MAE$\downarrow$ & Fr\'echet$\downarrow$ & Condition$\uparrow$ & Full$\uparrow$\\\midrule
Base & -- & 256 & 44.55 & 159.30 & 310.34 & 15/128 (11.7\%) & 5.9\% \\
Direct RL & 300 & 253 & 27.95 & 134.90 & 260.87 & 33/189 (17.5\%) & 12.9\% \\
\midrule
Point SFT (historical, thinking off) & 398 & 256 & 30.39 & 154.18 & 278.91 & 59/196 (30.1\%) & 23.0\% \\
Point SFT + RL & 200 & 249 & 45.23 & 138.64 & 262.47 & 38/158 (24.1\%) & 14.8\% \\
\midrule
Expert SFT & 204 & 255 & 37.75 & 162.07 & 305.08 & 31/173 (17.9\%) & 12.1\% \\
Expert + RL (399) & 399 & 256 & 43.14 & 128.18 & 256.44 & 7/93 (7.5\%) & 2.7\% \\
Expert + RL (500) & 500 & 254 & 46.81 & 121.95 & 252.49 & 5/91 (5.5\%) & 2.0\% \\
Expert + post-contact MSE RL & 100 & 256 & 41.36 & 152.53 & 276.08 & 25/168 (14.9\%) & 9.8\% \\
Expert + motion/count RL & 600 & 256 & 32.53 & 130.44 & 252.88 & 45/188 (23.9\%) & 17.6\% \\
\midrule
Eight-slot SFT & 200 & 255 & 38.47 & 154.59 & 277.53 & 23/177 (13.0\%) & 9.0\% \\
Eight-slot SFT + RL & 450 & 253 & 41.14 & 136.12 & 261.61 & 0/162 (0.0\%) & 0.0\% \\
\bottomrule\end{tabular}\end{table*}

\subsection{Training Lineage and Evaluation Settings}
Direct RL starts from the base model, and point-SFT RL starts from merged two-epoch point-SFT weights. The expert branches start from the same CoT-SFT weights: post-contact-MSE and motion/count variants restart independently, while steps 399 and 500 are checkpoints from one continuing RL run. Eight-slot RL starts from eight-slot trajectory SFT at step 200, not from expert SFT. The RL branches use the same 6,398 training trajectories.

The expert-initialized and eight-slot runs use group-relative advantages (GRPO~\cite{shao2024deepseekmath}) with a GSPO policy objective~\cite{zheng2025gspo}, updating the full language model while freezing the vision tower. This uses existing optimization methods and is not parameter-budget matched to LoRA SFT. The archived eight-slot configuration is listed below; its log spans 526 updates, whereas evaluation uses checkpoint 450.

\begin{table}[htbp]\centering\small
\caption{Archived eight-slot RL configuration. Training draws eight completions per prompt; test sampling is separate.}
\label{tab:supp-rl-config}
\begin{tabular}{@{}lr@{}}\toprule
Setting & Value\\\midrule
Devices / mixed precision & 8 / BF16\\
Prompt batch / completions per prompt & 8 / 8\\
Mini-batch / per-device micro-batch & 8 / 1\\
Peak learning rate / warmup steps & $10^{-6}$ / 10\\
Weight decay / gradient clipping & 0.1 / 1.0\\
KL loss coefficient & $10^{-4}$\\
Lower / upper clipping & 0.0003 / 0.0004\\
Maximum prompt / response tokens & 4,096 / 16,384\\
Training temperature / top-$p$ & 1.0 / 1.0\\
Test temperature / top-$p$ & 1.0 / 0.7\\
Data shuffle seed & 42\\\bottomrule
\end{tabular}\end{table}
The additional RL evaluations generate once per stroke, retain failures, and do not select a per-case best answer. Inputs contain only the pre-strike image, legally-on color, and the corresponding task prompt. Native medium thinking is enabled with a 16,384-token generation limit. The historical point-SFT run with thinking off is explicitly separated: it diagnoses reward--metric behavior rather than replacing the thinking-enabled main comparison. Some historical SFT and additional RL runs use different hardware and inference backends, so differences are not a weights-only controlled experiment.

Checkpoint selection is not a uniform test-score search. The motion/count branch selects step 600 among the retained steps 600, 650, and 700 using training reward and stopping diagnostics; earlier weights were not fully retained. Step 200 for point-SFT RL was selected before this comparison. We do not interpret these runs as method-wise optima or combine per-metric best values from different runs.

\subsection{Why Penalties Do Not Eliminate Three-Point Shortcuts}
We first penalized near-stationary post-contact outputs by up to 0.15 in point-SFT RL, then capped count-mismatch credit and gated first-leg motion in separate expert-initialized runs. These mechanisms target different failures; they are not simultaneously active penalties or a controlled incremental ablation. A motion-deficit penalty alone does not test whether a cushion event is missing: a three-point answer with nonzero post-contact motion may still omit a rebound.

The early penalty uses the larger deficit in the first leg from $P_2$ and the maximum radial extent about $P_2$. Reference-dependent thresholds are one quarter of the reference first leg (capped at 12) and one quarter of its radial extent; each term activates only when its reference motion exceeds 5. These distances use image-diagonal normalization to 1000. Radial extent prevents inflating motion with local zigzags, but does not ensure event completeness.

For the motion/count branch analyzed here, valid-output reward is given below. Let $n,m$ denote reference and predicted point counts, $G_1,G_2$ Gaussian similarities for start and contact, $E$ the ordered mean squared Euclidean pixel error over $P_3$ through stop, and $d$ the stopping distance in pixels. Gaussian distances use image-diagonal normalization to 1000, with scales 28 and 42. Invalid outputs receive $-1$.
\begin{equation}\label{eq:supp-motion-reward}
\begin{aligned}
R &= 0.1+0.2G_1+0.2G_2+R_{\mathrm{post}},\\
R_{\mathrm{post}} &=
\begin{cases}
0.15q+\dfrac{0.35}{1+E/2500}, & m=n,\\[3pt]
0.15\left[\max(0,1-d/100)\right]^2, & m\ne n.
\end{cases}
\end{aligned}
\end{equation}
Here $q=\min(1,L_{\mathrm{pred}}/T)$, with $T=\min(60,\max(0,L_{\mathrm{ref}}-20)/2)$ in pixels and $q=1$ when $T=0$; $L$ is the $P_2$--$P_3$ length. The implementation applies this gate only in the count-matched branch. Count mismatch lowers the available reward ceiling but adds no negative penalty: sufficiently accurate format, start, and contact can still earn approximately 0.5, with a ceiling of 0.65, even when later events are omitted.

We therefore describe a reward shortcut, not a globally optimal three-point solution or intentional cheating: a perfect matched answer can still score 1. The test set already contains 133 three-point references, so three points alone are not an error. The stronger evidence of structural collapse is that all remaining 123 references with four or more points also receive three-point outputs. Nonempty thinking and valid formatting likewise do not establish complete physical reasoning.

\subsection{Reproducible Eight-Slot Reward}
The eight-slot answer contains a real-event prefix, a stop, and trailing padding; after parsing, it may contain fewer than eight real points. Invalid answers receive $-1$. Valid answers combine format, corresponding-point similarity, and post-contact route similarity. Let $n$ and $m$ be reference and predicted real-point counts and $d_i$ the original-image Euclidean pixel error of the $i$th pair:

\begin{equation}
\begin{aligned}
R &= 0.1 + 0.7R_{\mathrm{point}}+0.2R_{\mathrm{route}},\\
R_{\mathrm{point}} &= \frac{1}{n}\sum_{i=1}^{\min(m,n)}\frac{1}{1+(d_i/50)^2},\\
R_{\mathrm{route}} &= \frac{1}{1+(D_{\mathrm{post}}/56)^2}.
\end{aligned}
\end{equation}
$D_{\mathrm{post}}$ is discrete Fr\'echet distance from $P_2$ onward after 64-point resampling, preserving aspect ratio and normalizing the image diagonal to 1000. Reference padding earns no credit and missing predicted slots contribute zero. However, there is no explicit penalty for extra real points and no separate event-count or thinking-length reward. Optimizing coordinate similarity therefore does not guarantee learning the correct event structure.

\begin{figure*}[t]\centering
\includegraphics[width=.97\textwidth]{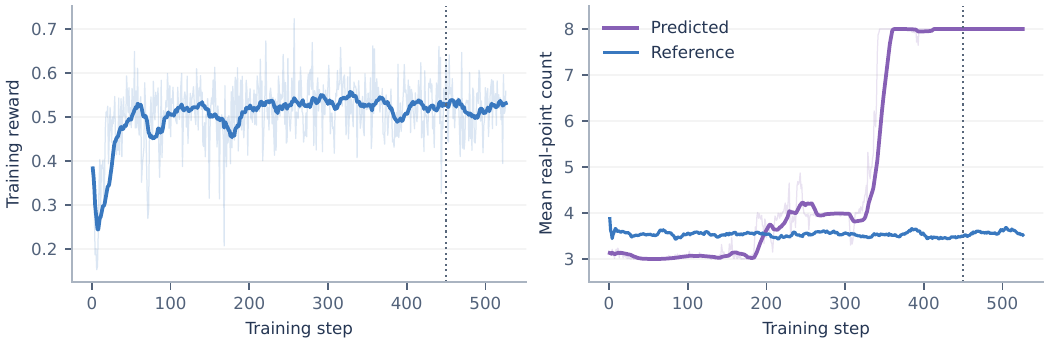}
\caption{Archived eight-slot RL dynamics. Faint curves are per-step means; solid curves are trailing averages of up to 20 steps. The dotted line marks evaluated checkpoint 450. Reference counts vary with training batches. Reward and point counts are training diagnostics, not test accuracy.}
\label{fig:supp-rl-dynamics}\end{figure*}
\subsection{Distance Improvements and Event Degeneration}
Motion/count RL reduces $P_2$ MAE from 37.75 to 32.53, Stop MAE from 162.07 to 130.44, and Fr\'echet from 305.08 to 252.88 relative to expert SFT; Condition changes from $31/173$ to $45/188$. Yet all 256 valid routes contain only three points. Since 123 test references have at least four points, improved mean distances and more screening passes can coexist with systematic event omission.

The gain is not solely an eligibility-denominator effect. On 161 strokes contact-eligible for both models, expert SFT passes 28 and RL passes 39 (17.4\% versus 24.2\%). Using all 256 inputs, passes increase from 31 to 45 (12.1\% to 17.6\%). Distance means, however, use 255 and 256 valid outputs, respectively; their relative reductions are not paired effects on an identical valid subset or claims of statistical significance.

\begin{table}[htbp]\centering\small
\caption{Real-point counts in completed RL inference. Failures remain within 256 inputs; 123 references have at least four points. Only legal trailing padding is removed.}
\label{tab:supp-rl-counts}
\begin{tabular}{@{}lrrrr@{}}\toprule
Configuration & 3 & 4--7 & 8 & No route\\\midrule
Reference & 133 & 123 & 0 & 0\\
Expert + RL (500) & 254 & 0 & 0 & 2\\
Expert + post-MSE RL & 255 & 1 & 0 & 0\\
Expert + motion/count RL & 256 & 0 & 0 & 0\\
Eight-slot SFT + RL & 0 & 0 & 253 & 3\\\bottomrule
\end{tabular}\end{table}
The other expert-initialized variants also favor minimal three-point answers: all 254 valid outputs at step 500 have three points, and post-contact-MSE RL produces 255 three-point and one four-point route. Conversely, all 253 valid eight-slot RL outputs declare eight real points although test references contain only 3--7. Its Stop MAE and Fr\'echet improve over eight-slot SFT, but Condition is $0/162$ because later events lack the required screening support; this does not prove that every route is physically impossible.

Figure~\ref{fig:supp-rl-dynamics} shows predicted real-point counts moving from approximately three toward eight while reference means remain much lower. This is consistent with a reward lacking an extra-point penalty, but one run does not isolate causality. We therefore report event count, event type, and continuous geometry separately rather than treating reward growth as sufficient evidence of improved physical understanding.

\subsection{Why Screening Passes Do Not Replace Route Quality}
The historical point-SFT run with thinking off passes Condition on 59/256 inputs, versus 45/256 for motion/count RL, although RL has better mean Fr\'echet and stopping error. On their 171 shared contact-eligible strokes, passes remain 55 versus 41. In the paired 256-stroke comparison, RL has lower Fr\'echet on 139 strokes and SFT on 117. The difference therefore reflects not only eligibility denominators but also the conjunction of departure, stopping, and event thresholds.

The screen audit also finds four accepted historical point-SFT routes with a separate warning about possible post-contact obstacles, a warning not propagated as a rejection term in the frozen Condition rule. Six accepted routes use reference-supported contact fallback. These cases expose the engine's coverage boundary, not four or six dynamically verified ground-truth errors. A future scorer should explicitly audit undeclared post-contact interactions while accounting for detection and spin uncertainty.

\clearpage
\twocolumn[{%
\begin{minipage}{\textwidth}
\captionsetup{hypcap=false}
\subsection{Reference-Aligned Local Improvements}
We select qualitative examples from all 256 strokes using contact, departure, stop, and event count jointly, rather than screening status alone. The two strokes below come from different matches; both references have event support and no provenance flags. Reference, SFT, and RL panels use the same original image, crop, and archived coordinates, with arrows following point order. They demonstrate agreement with the recorded route, not dynamically certified tactical optimality.

\centering
\includegraphics[width=.96\textwidth]{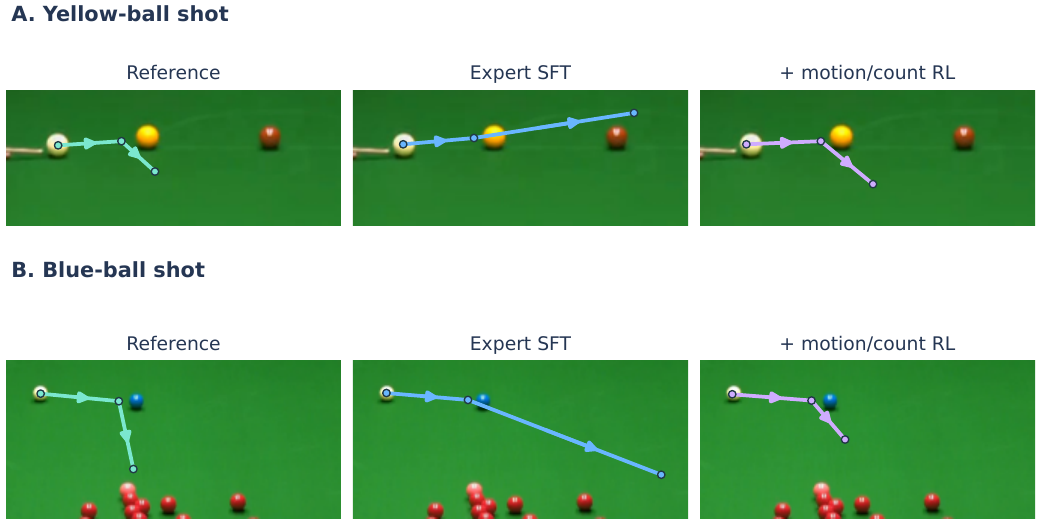}
\captionof{figure}{Local improvements on simple three-point routes. Left: reference; middle: expert SFT; right: subsequent motion/count RL. \textbf{A}: RL recovers the reference's downward-right departure. \textbf{B}: RL reduces the rightward deviation and excessive stopping distance, but still does not reproduce the exact stop. Neither case contains a cushion event; these examples do not establish reliable rebound prediction.}
\label{fig:supp-rl-improvements}
\end{minipage}
\vspace{10pt}
}]

\textbf{A: correcting departure.} In the yellow-ball example, SFT moves upward-right after contact while the reference moves downward-right; RL recovers the latter direction. Rectified-table departure error decreases from $97.8^\circ$ to $1.6^\circ$, and stopping-coordinate RMSE from 105.8 to 20.3 pixels. The RL route remains slightly too long, so this is closer reference agreement, not exact prediction.

\begin{observedcasebox}{Claude Opus 5.5 --- same-input comparison}
``The cue ball is just left of the yellow on almost the same line. The brown sits further along that line.''\\[4pt]
``A stun shot makes the cue ball drift slightly down and right, then stop.''
\end{observedcasebox}
This API explanation and its paired prediction use the input of case A: departure error is $10.6^\circ$ and stopping-coordinate RMSE 37.6 pixels. The text is not RL reasoning; stun is the API model's proposed mechanism, not a measured cue action.

\newpage
\textbf{B: reducing directional and distance errors.} In the blue-ball example, SFT travels excessively to the right after contact; RL departs closer to the reference's downward direction. Departure error decreases from $37.1^\circ$ to $12.3^\circ$, and stopping-coordinate RMSE from 220.4 to 42.4 pixels. RL nevertheless stops short and to the right. Both references already have three points; these gains do not imply preservation of longer event sequences.

\begin{modeloutputbox}{Motion/count RL --- recorded prediction}
{\ttfamily\footnotesize\raggedright
\{"points": [[419,458], [490,468],\\
\hspace*{8pt}[520,530]],\\
"point\_types": ["start",\\
\hspace*{8pt}"first\_contact","stop"]\}\par}
\end{modeloutputbox}
The box reproduces the plotted evaluation record. Held-out RL thinking is unavailable in the accessible archive; the later training excerpt is separate.

For motion/count RL, only these two strokes meet the qualitative filter: matching event count, contact error below 15 pixels, departure error below $20^\circ$, stop RMSE below 60 pixels, event-supported references, a screening pass, and no provenance flags. This post-hoc filter changes neither benchmark scoring nor overall-success estimates.

\clearpage
\twocolumn[{%
\begin{minipage}{\textwidth}
\captionsetup{hypcap=false}
\centering
\includegraphics[width=.96\textwidth]{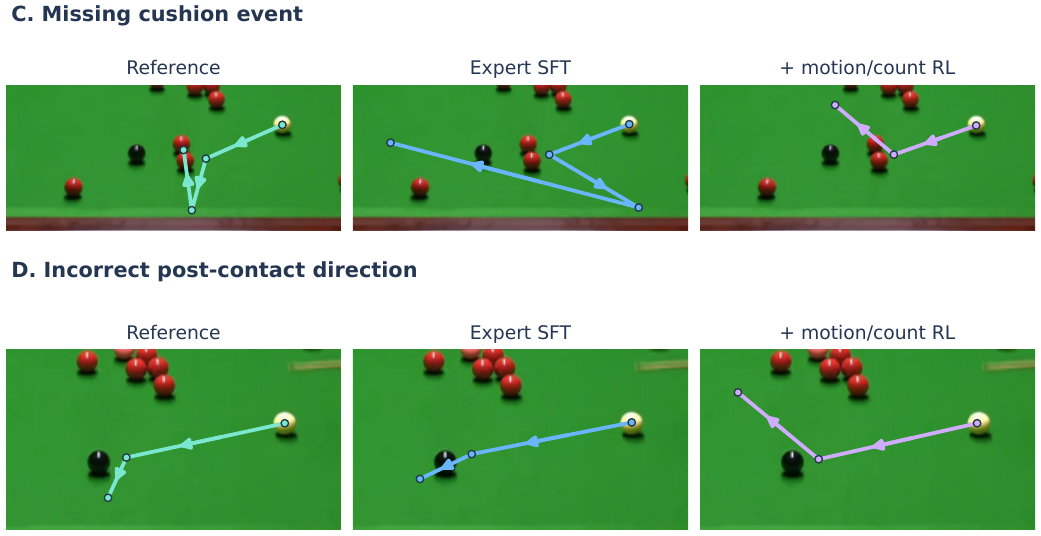}
\captionof{figure}{Failure diagnostics, separate from the improvements above. Columns show reference, expert SFT, and subsequent RL with explicit motion arrows. \textbf{C}: RL omits a reference cushion event. \textbf{D}: RL reverses the reference-relative departure despite matching point count. SFT is also imperfect in both cases; these panels are not successful predictions.}
\label{fig:supp-rl-failures}
\end{minipage}
\vspace{10pt}
}]

\textbf{C: both outputs contain errors.} SFT retains a bottom-cushion event, but its rebound position, stop, and departure differ from the reference (departure error $42.8^\circ$). RL removes that event and increases departure error to $146.2^\circ$. This is a regression case: proximity to some endpoints or retaining a rebound label is insufficient evidence of a correct route.

\newpage
\textbf{D: correct count does not ensure direction.} Both models output three points, with $P_2$ errors of 4.4 and 3.4 pixels, but departure errors of $31.0^\circ$ and $141.5^\circ$, respectively. SFT also fails to reproduce the reference exactly; RL introduces a much larger directional error. Neither a screening pass nor a small $P_2$ error is treated as whole-stroke success in this example.

\clearpage
\twocolumn[{%
\begin{minipage}{\textwidth}
\captionsetup{hypcap=false}
\subsection{A Reward Shortcut in an Actual Training Response}
\centering
\includegraphics[width=.96\textwidth]{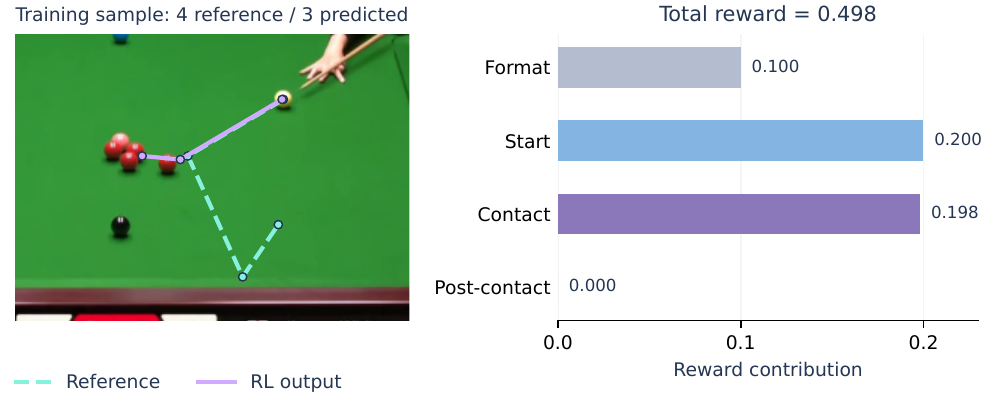}
\captionof{figure}{An original step-600 training completion and its logged reward decomposition. The four-point reference includes a bottom-cushion rebound; the model outputs three points. Post-contact credit is zero, yet format, start, and contact contribute 0.498. This diagnoses training behavior; it is neither an additional test case nor independently verified physical ground truth.}
\label{fig:supp-rl-shortcut}
\end{minipage}
\vspace{10pt}
}]

The entire thinking sentence in Fig.~\ref{fig:supp-rl-shortcut} is: ``The cue ball P1 is at approximately (630, 561).'' It is followed by $(630,561)$, $(550,645)$, and $(520,640)$, typed as start, first contact, and stop; the reference has four points including a cushion event. No argument about rebound, spin, or stopping is present, and we do not supply one on the model's behalf. The source-image hash matches the training manifest.

The completion receives 0.100 format credit, 0.1999 start credit, 0.1981 contact credit, and zero post-contact credit, totaling 0.4980; stopping error is 230.1 pixels. All eight completions for this prompt in the batch have three points, scoring 0.4980--0.4993. Even with capped mismatch credit, the observed policy can concentrate on the first two points while omitting later events. This is a local reward shortcut, not evidence that complete routes are unlearnable.

This training reference comes from the automatic pipeline and is not marked independently reviewed. It establishes the supervision and reward actually encountered, not independent physical truth. Unlike the held-out SFT excerpts above, this text is an RL training completion. We assess reasoning through its correspondence with events and coordinates, rather than treating fluent explanation as evidence of correctness.

\section{Reproducibility, Release, and Scope}\label{supp:release}
We release the processing pipeline, evaluation implementation, prompt templates, training configurations, the stroke annotations with their scoring contexts, the teacher rationales, and two 27B checkpoints (point SFT and direct RL); links are given on the first page. The weights of the ball detector used for tracking are not yet released. Broadcast videos are subject to copyright and must be acquired independently from authorized sources. The released annotations provide source identities, time intervals, and derived-sample mappings, and a released tool cuts the exact pre-strike frames from the user's own copies, so no raw footage is redistributed.

Reproduction requires fixed image/reference manifests, coordinate transforms, predictions, scoring configurations, and output coverage. Success rates retain passed, contact-eligible, and full-input counts; common contact-eligible subsets diagnose denominator changes. Different training or inference runs remain separate rather than being merged by best metric. Training rewards and test-screen definitions are preserved separately to distinguish reward changes from evaluation improvements.

The central limitation is that a single image admits multiple reasonable actions while execution parameters are only partially observed. Contact gating reduces target-choice ambiguity but cannot value every alternative attacking or defensive strategy. Current engine constraints are measurable diagnostics, not full dynamical certification of spin, friction, and force. Future scoring will combine simulation, expert preferences, and execution uncertainty to assess the quality of shot choices more directly.

SFT and RL show adaptation benefits from the data, but gains depend on metrics and output structure. Further use of these data calls for studying event completeness and interaction consistency with matched samples, matched budgets, and independent validation.

\end{document}